\documentclass{article}

\PassOptionsToPackage{numbers, compress}{natbib}

\usepackage[main, final]{neurips_2026}

\usepackage[utf8]{inputenc}
\usepackage[T1]{fontenc}
\usepackage{hyperref}
\usepackage{hyperref}
\hypersetup{
    colorlinks=true,
    linkcolor=blue,
    citecolor=blue,
    urlcolor=blue
}
\usepackage{url}
\usepackage{booktabs}
\usepackage{amsfonts}
\usepackage{nicefrac}
\usepackage{microtype}
\usepackage{xcolor}

\usepackage{amsmath}
\usepackage{amssymb}
\usepackage{mathtools}

\usepackage[most]{tcolorbox}
\usepackage{listings}
\usepackage{caption}
\usepackage{placeins}

\lstdefinestyle{promptstyle}{
  basicstyle=\ttfamily\footnotesize,
  breaklines=true,
  columns=fullflexible,
  keepspaces=true,
  showstringspaces=false
}

\newtcblisting{promptbox}{
  enhanced,
  colback=yellow!4!white,
  colframe=orange!85!black,
  boxrule=0.8pt,
  arc=3mm,
  left=6pt,
  right=6pt,
  top=6pt,
  bottom=6pt,
  listing only,
  listing options={style=promptstyle}
}

\usepackage{makecell}
\usepackage{pifont}
\usepackage{graphicx}
\usepackage[table]{xcolor}

\title{RRL-HOI: Reflective Reinforcement Learning for Open-Vocabulary HOI Detection}

\author{%
  Yongchao Xu$^{1,*}$ \quad Junfeng Wang$^{1,*}$ \quad Jiawei Liu$^{1,\dagger}$ \quad Yufei Zheng$^1$ \quad Sen Tao$^2$ \\
  \bfseries Tao Jiang$^3$ \quad Jiangbo Ai$^3$ \quad Jin Zhang$^3$ \quad Zheng-Jun Zha$^1$\\
  $^1$MoE Key Lab of BIPC, University of Science and Technology of China \\
  $^{2}$University of Chinese Academy of Sciences \\
  $^{3}$Alibaba Group \\
  {\tt\small \{yongchaoxu, jfwang2002, zyf2001\}@mail.ustc.edu.cn} \\
  {\tt\small \{jwliu6, zhazj\}@ustc.edu.cn}
  \\ {\tt\small taosen23@mail.ucas.ac.cn} \\
  {\tt\small \{cigarette.jt, aijiangbo.ajb, zj146372\}@alibaba-inc.com}
  \\[3pt]
  \normalfont\small $^{*}$Equal contribution.\quad $^{\dagger}$Corresponding author.
}

\begin{document}

\maketitle

\begin{abstract}
  Open-Vocabulary Human-Object Interaction (HOI) detection aims to localize interacting human-object pairs while generalizing to novel interaction categories beyond the training set.
  Although Multimodal Large Language Models (MLLMs) exhibit strong open-vocabulary understanding, directly applying MLLMs to HOI detection remains challenging, as language-prior hallucinations and coupled localization-semantic errors can destabilize structured HOI predictions. 
  To address these issues, we propose RRL-HOI, a novel Reflective Reinforcement Learning framework that trains MLLMs to follow a verify-and-revise self-correction policy.
  Specifically, RRL-HOI first adapts MLLMs to produce box-grounded HOI triplets, and then introduces an executable reflection mechanism that targets the two failure modes through structured edits over localization, human-object pairing, and interaction semantics.
  In this way, localization and pairing edits mitigate localization-semantic coupling, while interaction-semantic edits suppress visually unsupported language-prior predictions.
  To further improve this reflection mechanism, RRL-HOI formulates reflection as a reinforcement learning objective trained with GRPO, where the reward jointly considers localization quality, pair-association correctness, interaction correctness, and edit consistency. Through reward-driven policy learning, RRL-HOI turns open-vocabulary recognition from a single-step generative prediction into an explicit verify-and-revise decision process, thereby bridging the gap between general multimodal understanding and precise interaction detection.
  Extensive experiments on two standard open-vocabulary HOI detection benchmarks demonstrate the effectiveness of our method.
  Code is publicly available.\footnote{\url{https://github.com/xuyongchao-bot/RRL-HOI}}

\end{abstract}

\section{Introduction}

Human-Object Interaction (HOI) detection aims to localize interacting human-object pairs and recognize their interactions,
typically represented as a set of $\langle$\textit{human, action, object}$\rangle$ triplets.
However, real-world interactions are long-tailed, compositional, and constantly evolving, making it difficult for closed-vocabulary detectors~\cite{liao2020ppdm,ulutan2020vsgnet,zhang2021mining,zhang2022efficient} to cover unseen actions, objects, and their novel combinations~\cite{lei2024exploring,wang2022learning}. This motivates Open-Vocabulary HOI (OV-HOI) detection, which requires recognizing novel interaction categories while preserving accurate human-object localization \cite{lei2025exploring,lin2025sgc}.

Recently, Multimodal Large Language Models (MLLMs) ~\cite{bai2025qwen3,2025Qwen2,dai2023instructblip,liu2023visual,wang2024qwen2,zhu2023minigpt} provide a promising way to address this open-vocabulary requirement. With rich linguistic knowledge, cross-modal alignment, and instruction-following abilities, MLLMs can interpret unseen interaction concepts through natural language rather than relying on fixed classifiers or predefined label spaces \cite{lai2024lisa,yin2025rod,zhang2024groundhog}. This makes them a natural foundation for flexible OV-HOI reasoning.

\begin{figure*}[t]
    \centering
    \includegraphics[width=\textwidth]{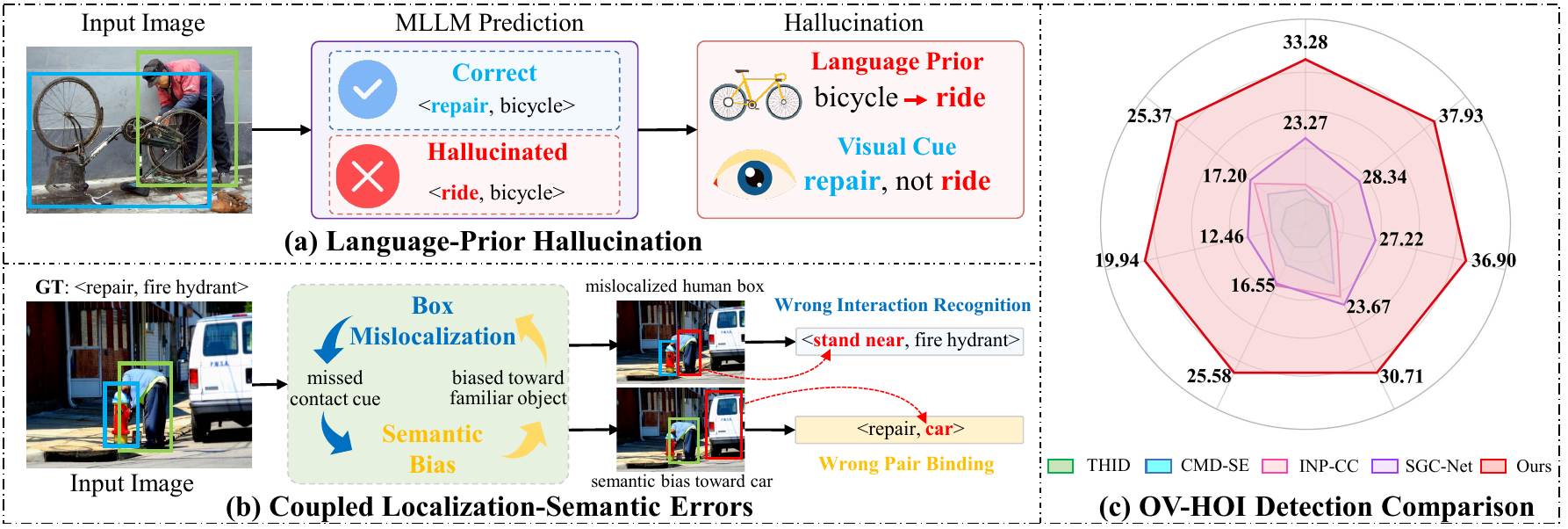}
    \vspace{-15pt}
    \caption{
    \textbf{Motivation and performance comparison of RRL-HOI.}
MLLM-based OV-HOI detection suffers from two key issues: \textbf{(a)} \textit{language-prior hallucination}, where visually unsupported interactions are predicted from common priors, and \textbf{(b)} \textit{coupled localization-semantic errors}, where inaccurate boxes or pairings lead to wrong interaction recognition. \textbf{(c)} RRL-HOI addresses these issues through reflective verify-and-revise prediction, achieving stronger OV-HOI performance across benchmarks.
    }
    \label{fig:intro_framework}
    \vspace{-12pt}
\end{figure*}

However, directly adapting MLLMs to OV-HOI detection still suffers from two key challenges, as observed in a directly adapted MLLM baseline:
\textbf{(1) Language-Prior Hallucination}: Although MLLMs possess rich open-vocabulary knowledge, they tend to over-rely on linguistic priors when visual evidence is weak or ambiguous \cite{chen2024multi,zhou2024mitigating}. 
As shown in Figure~\ref{fig:intro_framework} (a), even though the image supports the interaction ``repair bicycle'', the model predicts the more common but visually unsupported interaction ``ride bicycle''. 
Such plausible hallucinations are especially harmful for rare or unseen interactions, undermining the reliability of structured HOI outputs. 
\textbf{(2) Coupled Localization-Semantic Errors}: HOI detection requires the model to localize the human and object, bind them as an interaction pair, and recognize the interaction semantics. 
As shown in Figure~\ref{fig:intro_framework} (b), the ground-truth interaction is ``repair fire hydrant'', which relies on the contact between the human and the fire hydrant. 
In this case, the inaccurate human box misses the hand-contact region, causing the model to lose the key repair cue and misclassify the interaction as a weaker spatial relation, \textit{e.g.}, ``stand near fire hydrant''. 
Meanwhile, driven by the semantic prior of ``repair'', the model is biased toward a more typical repairable object and incorrectly binds the action to the nearby car, producing ``repair car''. 
This example shows that localization, pair assignment, and interaction recognition are tightly coupled: an error in one component can trigger errors in the others \cite{kim2023relational,xu2025hoimamba}, making single-step MLLM generation unstable for box-grounded HOI prediction.

To address these issues, we propose RRL-HOI, a novel Reflective Reinforcement Learning framework that redefines MLLM-based OV-HOI detection as an explicit verify-and-revise decision process. Rather than treating OV-HOI detection as a single-step generative prediction, RRL-HOI first adapts the MLLM to produce box-grounded HOI triplets as an inspectable intermediate state. It then introduces an executable reflection mechanism that converts self-correction into structured edits over localization, human-object pairing, and interaction semantics, directly targeting \textit{language-prior hallucinations} and \textit{coupled localization-semantic errors}. To make this revision process learnable and outcome-driven, RRL-HOI further optimizes the reflection policy with GRPO~\cite{shao2024deepseekmath}, where verifiable rewards favor edit trajectories that improve localization quality, pair-association correctness, interaction correctness, and edit consistency. Through reward-driven reflection optimization, RRL-HOI bridges general multimodal understanding and precise interaction detection by transforming MLLM predictions into verifiable and revisable structured HOI decisions.
This design is empirically substantiated by Figure~\ref{fig:intro_framework} (c), where RRL-HOI consistently outperforms prior methods across various open-vocabulary metrics.

Our main contributions can be summarized as follows:

\begin{itemize}
\item 
We propose RRL-HOI, a reflective reinforcement learning paradigm for MLLM-based OV-HOI detection, which shifts OV-HOI recognition from direct triplet generation to a structured verify-and-revise decision process over box-grounded HOI predictions.

\item 
We introduce an executable reflection mechanism that unifies box adjustment, pair rebinding, and interaction refinement to explicitly correct language-prior hallucinations and coupled localization-semantic errors, and we further train it with GRPO and verifiable rewards to favor corrections that genuinely improve final HOI predictions.

\item 
Our method outperforms previous state-of-the-art methods on two public benchmarks HICO-DET~\cite{chao2018learning} and SWIG-HOI~\cite{wang2021discovering}, demonstrating its adaptability to various novel interactions.

\end{itemize}

\section{Related Work}

\textbf{Open-Vocabulary HOI Detection.} 
Open-Vocabulary Human-Object Interaction (OV-HOI) detection aims to recognize interaction categories absent from the training set~\cite{wang2022learning,xu2026learning}. Traditional HOI methods typically rely on predefined category spaces \cite{tamura2021qpic,zhang2021mining}, focusing on human-object pair localization and interaction classification. To improve recognition of unseen interactions, THID~\cite{wang2022learning} first learns transferable HOI representations with natural language supervision. Later OV-HOI methods exploit the open-vocabulary knowledge of Vision-Language Models  \cite{li2022blip,radford2021learning} and Large Language Models (LLMs) \cite{biderman2023pythia,brown2020language,driess2023palm,iyer2022opt} for interaction semantic modeling. For example, CMD-SE~\cite{lei2024exploring} uses LLMs to generate fine-grained human body-part descriptions. INP-CC~\cite{lei2025open} reduces semantic confusion with interaction-aware prompts and concept calibration. SGC-Net~\cite{lin2025sgc} improves open-vocabulary recognition via multi-granularity visual alignment and hierarchical semantic comparison. 
Despite these advances, existing methods still largely rely on CLIP-style task-specific frameworks, while the rich open-vocabulary reasoning potential of MLLMs for OV-HOI detection remains underexplored.

\textbf{MLLMs for Visual Understanding.}
Multimodal Large Language Models (MLLMs) integrate visual encoders with LLMs, demonstrating strong capabilities in general visual understanding, visual question answering, and instruction following.
LLaVA~\cite{liu2023visual} builds a general-purpose vision-language dialogue model through visual instruction tuning, while MiniGPT-4~\cite{zhu2023minigpt} and InstructBLIP~\cite{dai2023instructblip} further enhance multimodal understanding via visual feature alignment and instruction tuning.
The Qwen-VL family \cite{bai2025qwen3,2025Qwen2,wang2024qwen2} shows strong multimodal perception and spatial localization capabilities for image and video understanding, supporting fine-grained visual comprehension and object grounding.
Qwen2.5-VL \cite{2025Qwen2} improves multimodal understanding with dynamic resolution processing, absolute time encoding, and Window Attention, while Qwen3-VL \cite{bai2025qwen3} extends the series to long-context text-image-video reasoning with enhanced spatial-temporal modeling.

\textbf{Reinforcement Learning for MLLM Reasoning.}
Reinforcement learning has recently emerged as a key approach for eliciting reasoning abilities in large models \cite{wang2026learning,xu2026videoevolve,ye2026coevo,ye2026principles}. OpenAI-o1 \cite{jaech2024openai} trains models with large-scale reinforcement learning to reason using chain-of-thought, significantly advancing the development of reasoning models. DeepSeek-R1 \cite{guo2025deepseek} further shows that reinforcement learning alone can induce complex behaviors such as self-reflection, verification, and multi-step reasoning, achieving strong performance on math, coding, and general reasoning tasks. Building on this trend, Kimi k1.5 \cite{team2025kimi} extends reinforcement learning to multimodal large model training, improving cross-modal reasoning through long-context scaling and enhanced policy optimization. In addition, SCoRe \cite{kumar2024training} improves the self-correction ability of language models through multi-turn online reinforcement learning, while Visual-RFT \cite{liu2025visual} introduces R1-style reinforcement learning into visual perception tasks with verifiable rewards for multimodal models.
However, existing methods struggle with language-prior hallucinations \cite{zhou2024mitigating} and limited cross-modal consistency \cite{zhang2024cross}, which hinder reliable structured prediction in OV-HOI detection.

\section{Method}

\subsection{Overview}

\begin{figure*}[t]
    \centering
    \includegraphics[width=\textwidth]{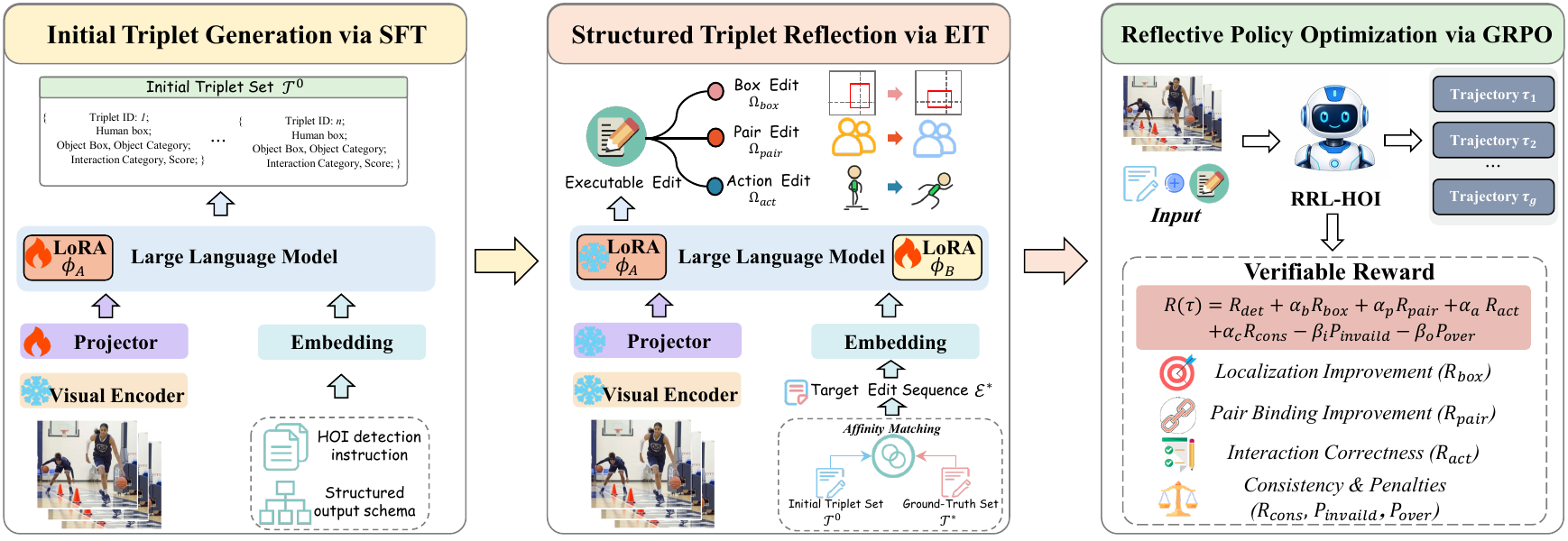}
    \caption{\textbf{Overview of our RRL-HOI framework.}
    RRL-HOI consists of three stages: \textbf{Stage-1} SFT generates initial box-grounded triplets, \textbf{Stage-2} EIT learns executable triplet edits, and \textbf{Stage-3} GRPO optimizes the reflection policy with verifiable rewards.
    This pipeline turns OV-HOI detection from direct triplet generation into a structured verify-and-revise process.
    }
    \label{fig:pipeline}
\end{figure*}

As illustrated in Figure \ref{fig:pipeline}, 
the training pipeline of RRL-HOI consists of three sequential stages: \textit{\textbf{(1)} Initial Triplet Generation via Supervised Fine-Tuning} (Sec. \ref{Sec.3.3}) learns to generate initial triplets directly, \textit{\textbf{(2)} Structured Triplet Reflection via Edit Instruction Tuning} (Sec. \ref{Sec.3.4}) learns structured edit-based reflection and revision, and \textit{\textbf{(3)} Reflective Policy Optimization via GRPO} (Sec. \ref{Sec.3.5}) further optimizes the reflection policy by rewarding edit trajectories that improve final HOI prediction quality.

\subsection{Problem Formulation}

Given an input image $I \in \mathbb{R}^{H\times W\times 3}$, open-vocabulary HOI detection aims to predict a structured set of human-object interaction triplets:
\begin{equation}
\mathcal{T}=\{T_i\}_{i=1}^{N},
\quad
T_i=\langle B_i^h,B_i^o,\mathcal{A}_i,\mathbf{s}_i\rangle .
\label{eq:triplet_formulation}
\end{equation}
Here, $B_i^h$ and $B_i^o$ denote the human and object bounding boxes of the $i$-th interaction instance, $\mathcal{A}_i\subseteq\mathcal{V}$ is the set of interaction verbs assigned to the human-object pair, $\mathcal{V}$ is the open-vocabulary interaction space, and $\mathbf{s}_i$ denotes the corresponding confidence scores. Since RRL-HOI does not rely on an external detector, each box is represented by normalized coordinate tokens:
\begin{equation}
B=[x_1,y_1,x_2,y_2],
\quad
x_1,y_1,x_2,y_2\in\{0,\ldots,K\},
\label{eq:box_token}
\end{equation}
where $K$ is the coordinate quantization resolution.

RRL-HOI formulates OV-HOI prediction as an initial structured generation process followed by reflective edit-based revision. 
Specifically, the initial policy $\pi_{\mathrm{init}}$ first produces an initial triplet set $\mathcal{T}^{0}$ from the input image $I$, and the reflection policy $\pi_{\theta}$ then predicts an executable edit sequence $\mathcal{E}$ conditioned on both $I$ and $\mathcal{T}^{0}$. 
The predicted edits are finally applied to obtain the revised triplet set $\mathcal{T}^{1}$:
\begin{equation}
\mathcal{T}^{0}=\pi_{\mathrm{init}}(I),
\quad
\mathcal{E}\sim\pi_{\theta}(\mathcal{E}\mid I,\mathcal{T}^{0}),
\quad
\mathcal{T}^{1}=\operatorname{Apply}(\mathcal{T}^{0},\mathcal{E}).
\label{eq:reflective_revision}
\end{equation}
Here, $\operatorname{Apply}(\cdot)$ denotes the deterministic execution of the predicted edits on the initial triplets.

The objective of reflection is to improve the triplet-level quality with respect to the ground-truth triplet set $\mathcal{T}^{\ast}$:
\begin{equation}
Q(\mathcal{T}^{1},\mathcal{T}^{\ast})
>
Q(\mathcal{T}^{0},\mathcal{T}^{\ast}),
\label{eq:reflection_objective}
\end{equation}
where $Q(\cdot,\cdot)$ denotes a triplet-level quality function. 
This formulation casts open-vocabulary HOI detection as a ``verify-and-revise'' process, enabling localization, pair binding, and interaction semantics to be optimized within a unified box-level triplet space.

\subsection{Initial Triplet Generation via Supervised Fine-Tuning}
\label{Sec.3.3}
In the first stage, we train the MLLM to directly generate the initial triplet set $\mathcal{T}^{0}$. Given the frozen MLLM backbone $\Theta_0$ and  the trainable initial LoRA adapter $\phi_A$, the initial prediction policy is:
\begin{equation}
\pi_{\mathrm{init}}(I)
=
f_{\Theta_0,\phi_A}(I).
\label{eq:init_policy}
\end{equation}

The first stage prompt contains the image $I$, the HOI detection instruction, and the required structured output schema. No proposals or candidate boxes are provided. The detailed prompt is given in Appendix~\ref{app:stage1_prompt}.
The first stage objective $\mathcal{L}_{\mathrm{init}}$ is defined as:
\begin{equation}
\mathcal{L}_{\mathrm{init}}
=
\mathcal{L}_{\mathrm{tri}}
+
\lambda_b\mathcal{L}_{\mathrm{box}}
+
\lambda_a\mathcal{L}_{\mathrm{act}}.
\label{eq:init_loss}
\end{equation}
Here, $\mathcal{L}_{\mathrm{tri}}$ supervises the structured triplet output format, $\mathcal{L}_{\mathrm{box}}$ supervises normalized box-coordinate tokens, and $\mathcal{L}_{\mathrm{act}}$ supervises interaction verbs. The coefficients $\lambda_b$ and $\lambda_a$ balance localization and interaction supervision.

This stage provides a cold-start triplet predictor. Its predictions do not need to be perfect, but they must be structured enough to support subsequent reflection. By grounding the initial prediction in normalized box-level triplets, this stage establishes an explicit localization-interaction space, enabling later reflection to operate on structured visual units rather than unconstrained textual responses.

\subsection{Structured Triplet Reflection via Edit Instruction Tuning}
\label{Sec.3.4}

\textbf{Reflection Adapter.}
Stage 2 trains the reflection adapter $\phi_B$ to revise the initial triplet set
$\mathcal{T}^{0}$. As illustrated in Figure~\ref{fig:pipeline}, this stage constructs target
edits by matching the initial triplets with ground-truth triplets, and then
trains $\phi_B$ to predict executable triplet-level revisions. Given the image
$I$ and the serialized $\mathcal{T}^{0}$, the reflection policy $\pi_{\theta}$
implemented by $\phi_B$ is supervised to generate a structured edit sequence
rather than free-form explanations.

\textbf{Affinity Matching.}
To construct supervision for edit instruction tuning, we match each initial
prediction $T_i^0\in\mathcal{T}^{0}$ with a ground-truth triplet
$T_j^\ast\in\mathcal{T}^{\ast}$. The affinity score combines human localization,
object localization, and interaction-semantic similarity:
\begin{equation}
S_{ij}
=
\lambda_h
\operatorname{IoU}(B_i^{h,0},B_j^{h,\ast})
+
\lambda_o
\operatorname{IoU}(B_i^{o,0},B_j^{o,\ast})
+
\lambda_i
\operatorname{F1}(\mathcal{A}_i^{0},\mathcal{A}_j^{\ast}).
\label{eq:affinity_score}
\end{equation}
Here, $B_i^{h,0}$ and $B_i^{o,0}$ are the predicted human and object boxes in
$T_i^0$, while $B_j^{h,\ast}$ and $B_j^{o,\ast}$ are the corresponding
ground-truth boxes in $T_j^\ast$. $\mathcal{A}_j^\ast$ denotes the ground-truth
interaction verb set. $\operatorname{F1}(\mathcal{A}_i^0,\mathcal{A}_j^\ast)$
measures the set-level overlap between the predicted and ground-truth verb sets,
rewarding correct verbs while penalizing missing and false verbs. $\lambda_h$,
$\lambda_o$, and $\lambda_i$ balance the three matching terms.

The optimal matching is then obtained by selecting the prediction-ground-truth
assignment with the maximum total affinity:
\begin{equation}
\mathcal{M}^{0}
=
\arg\max_{\mathcal{M}}
\sum_{(i,j)\in\mathcal{M}} S_{ij}.
\label{eq:matching}
\end{equation}
Here, $\mathcal{M}$ denotes a candidate matching between initial predictions and
ground-truth triplets, and each pair $(i,j)$ matches the initial triplet
$T_i^0$ to the ground-truth triplet $T_j^\ast$. The optimal matching
$\mathcal{M}^0$ is then used to identify how each initial prediction should be
revised.

\textbf{Target Edit Sequence.}
Based on $\mathcal{M}^{0}$, localization mismatches generate box edits, wrong
human-object associations generate pair edits, and missing or false verbs
generate action edits. These automatically constructed edits form the target
edit sequence:
\begin{equation}
\mathcal{E}^{\ast}=\{e_t^\ast\}_{t=1}^{T}, \quad 
e_t^\ast \in \Omega = 
\Omega_{\mathrm{box}} \cup \Omega_{\mathrm{pair}} \cup \Omega_{\mathrm{act}} .
\label{eq:edit_sequence}
\end{equation}
Here, each target edit $e_t^\ast$ is an executable operation selected from the
unified edit space $\Omega$. The three edit subsets specify what part of a
triplet is revised: $\Omega_{\mathrm{box}}$ updates human/object boxes by
keeping, adjusting, or replacing them; $\Omega_{\mathrm{pair}}$ corrects
human-object binding by rebinding, swapping, or removing pairs; and
$\Omega_{\mathrm{act}}$ refines interaction verbs by keeping, adding, removing,
or replacing them. The detailed reflection prompt and output schema are provided
in Appendix~\ref{app:stage2_prompt}.

For each triplet $T_i^0$, we update its interaction verbs through action edits.
Let $\mathcal{A}_i^0$ denote the initial verb set selected from the
open-vocabulary interaction space $\mathcal{V}$, where each verb $a$ is kept if
its confidence score $s_{i,a}^0$ is higher than the threshold $\gamma$. The
revised verb set $\mathcal{A}_i^1$ is obtained by adding visually supported
verbs $\Delta_i^{+}$ and removing unsupported verbs $\Delta_i^{-}$:
\begin{equation}
\mathcal{A}_i^{1}
=
(\mathcal{A}_i^{0}\cup \Delta_i^{+})\setminus \Delta_i^{-},
\quad
\mathcal{A}_i^{0}
=
\{a\in\mathcal{V}\mid s_{i,a}^{0}>\gamma\}.
\label{eq:act_edit}
\end{equation}
In this way, box editing, pair rebinding, and interaction editing allow the model
to correct localization errors, wrong pair assignments, and language-prior
hallucinations.

\textbf{Edit Instruction Tuning Objective.}
The reflection adapter $\phi_B$ is trained to imitate the target edit sequence
$\mathcal{E}^{\ast}$ in an autoregressive manner:
\begin{equation}
\mathcal{L}_{\mathrm{ref}}
=
-
\mathbb{E}_{(I,\mathcal{T}^{0},\mathcal{E}^{\ast})}
\left[
\sum_{t=1}^{T}
\log
\pi_{\theta}
(e_t^{\ast}
\mid
I,\mathcal{T}^{0},e_{<t}^{\ast})
\right].
\label{eq:reflection_sft}
\end{equation}
Here, $e_t^\ast$ is the $t$-th target edit, and $e_{<t}^\ast$ denotes the
previous target edits. By predicting the next edit conditioned on the
image, the initial triplets, and previous edits, the reflection adapter learns
how to transform triplet-level prediction errors into executable revisions.

By converting triplet-level prediction discrepancies into executable edit
supervision, RRL-HOI effectively builds a visually grounded revision space that
explicitly connects localization correction, pair reassignment, and interaction
verification.

\subsection{Reflective Policy Optimization via GRPO}
\label{Sec.3.5}

Stage 3 further optimizes the reflection policy with GRPO~\cite{shao2024deepseekmath}. 
Different from Stage 2, which imitates automatically constructed edit labels, GRPO compares multiple reflection trajectories for the same initial prediction and reinforces those that lead to verifiable HOI improvements.

Given an input $x=(I,\mathcal{T}^{0})$, where $I$ is the image and $\mathcal{T}^{0}$ is the initial triplet set, the old reflection policy $\pi_{\theta_{\mathrm{old}}}$ samples a group of $G$ trajectories:
\begin{equation}
\{\tau_g\}_{g=1}^{G}
\sim
\pi_{\theta_{\mathrm{old}}}(\tau\mid x),
\quad
\tau_g=(\mathcal{E}_g,\mathcal{T}_g^{1}),
\quad
\mathcal{T}_g^{1}
=
\operatorname{Apply}(\mathcal{T}^{0},\mathcal{E}_g).
\label{eq:trajectory_sampling}
\end{equation}
Here, each trajectory $\tau_g$ consists of a sampled edit sequence $\mathcal{E}_g$ and the revised triplet set $\mathcal{T}_g^{1}$ obtained after applying the edits. 
Each trajectory is assigned a verifiable reward $R(\tau_g)$ according to the quality of its revised HOI prediction.

Following GRPO, we compute the normalized advantage of each trajectory within the sampled group:
\begin{equation}
\hat{A}_g
=
\frac{
R(\tau_g)-\operatorname{mean}(\{R(\tau_1),\ldots,R(\tau_G)\})
}{
\operatorname{std}(\{R(\tau_1),\ldots,R(\tau_G)\})+\epsilon
}.
\label{eq:grpo_advantage}
\end{equation}
The advantage $\hat{A}_g$ measures whether trajectory $\tau_g$ performs better or worse than other sampled trajectories for the same initial prediction. 
This group-relative normalization reduces reward variance and encourages the model to prefer more effective reflection strategies.

The reflection policy is optimized with the clipped GRPO objective:
\begin{equation}
\mathcal{L}_{\mathrm{GRPO}}
=
-
\mathbb{E}
\left[
\frac{1}{G}
\sum_{g=1}^{G}
\min
\left(
\rho_g(\theta)\hat{A}_g,
\operatorname{clip}(\rho_g(\theta),1-\epsilon_c,1+\epsilon_c)\hat{A}_g
\right)
-
\beta_{\mathrm{KL}}
D_{\mathrm{KL}}(\pi_{\theta}\|\pi_{\mathrm{ref}})
\right].
\label{eq:grpo_loss}
\end{equation}
Here, $\rho_g(\theta)=\pi_{\theta}(\tau_g\mid x)/\pi_{\theta_{\mathrm{old}}}(\tau_g\mid x)$ is the policy ratio between the current reflection policy $\pi_{\theta}$ and the sampling policy $\pi_{\theta_{\mathrm{old}}}$. 
The clipping threshold $\epsilon_c$ stabilizes policy updates, while the KL term constrains $\pi_{\theta}$ to stay close to the frozen Stage-2 reflection model $\pi_{\mathrm{ref}}$. 
This prevents the policy from drifting away from the supervised executable edit format.

\paragraph{Verifiable Reward.}
The reward function evaluates whether a sampled reflection trajectory truly
improves the revised triplet set over the initial prediction:
\begin{equation}
R(\tau)
=
R_{\mathrm{det}}
+
\alpha_b R_{\mathrm{box}}
+
\alpha_p R_{\mathrm{pair}}
+
\alpha_a R_{\mathrm{act}}
+
\alpha_c R_{\mathrm{cons}}
-
\beta_i P_{\mathrm{invalid}}
-
\beta_o P_{\mathrm{over}}.
\label{eq:reward}
\end{equation}

Here, $R_{\mathrm{det}}$ measures the final HOI detection quality of the revised
triplets. The three improvement rewards, $R_{\mathrm{box}}$, $R_{\mathrm{pair}}$,
and $R_{\mathrm{act}}$, compare the revised prediction $\mathcal{T}^{1}$ with
the initial prediction $\mathcal{T}^{0}$ in terms of box localization,
human-object pair binding, and interaction-verb correctness, respectively. 
In this way, the reflection policy is encouraged to make edits only when they
lead to verifiable improvements over the initial triplets. 
In addition, $R_{\mathrm{cons}}$ encourages the predicted edits to be faithfully
reflected in the revised triplet set, while $P_{\mathrm{invalid}}$ and
$P_{\mathrm{over}}$ penalize invalid outputs and unnecessary over-editing. 
Detailed definitions of these reward components are provided in
Appendix~\ref{app:reward_details}.

Through group-relative optimization over multiple revision trajectories, the
reflection policy progressively favors edits that improve localization, pair
binding, and interaction correctness, rather than merely imitating heuristic
edit labels.

\subsection{Training and Inference}

\textbf{Training.} Stage 1 trains the initial adapter $\phi_A$, Stage 2 freezes $\phi_A$ and trains the reflection adapter $\phi_B$, and Stage 3 further optimizes only $\phi_B$ with GRPO while keeping the base MLLM and $\phi_A$ frozen. This decoupling stabilizes RL training by fixing the initial prediction distribution.

\textbf{Inference.}
At inference time, RRL-HOI performs prediction through a generate-and-revise
process. It first generates an initial triplet set $\mathcal{T}^{0}$ from the
input image, then predicts an executable edit sequence $\mathcal{E}$ to revise
boxes, pairings, and interaction verbs, and finally applies the edits to obtain
the final prediction:
\begin{equation}
\mathcal{T}^{0}=\pi_{\mathrm{init}}(I), \quad
\mathcal{E}=\pi_{\theta}(I,\mathcal{T}^{0}), \quad
\mathcal{T}^{1}=\operatorname{Apply}(\mathcal{T}^{0},\mathcal{E}).
\label{eq:inference_pipeline}
\end{equation}
For standard HOI evaluation, multi-verb triplets are expanded into single-verb
detections by sharing the same human-object boxes and assigning one verb and its confidence score to each entry.

\section{Experiments}

\subsection{Experimental Setting}
\textbf{Datasets and Evaluation Metrics.}
We evaluate the proposed RRL-HOI on two public OV-HOI detection datasets, HICO-DET \cite{chao2018learning} and SWIG-HOI~\cite{wang2021discovering}, and use the Mean Average Precision (mAP) metric on both datasets. Due to space limitations, a detailed description of these benchmarks and evaluation metrics  can be found in the Appendix~\ref{sec:app:data_settings}.

\textbf{Implementation Details.}
We adopt Qwen3-VL-8B \cite{bai2025qwen3} as the default base MLLM. To evaluate the generality of RRL-HOI across different MLLM backbones, we also report results with Qwen2.5-VL-7B \cite{2025Qwen2} under the same training and inference recipe. Unless otherwise specified, all experiments and ablation studies are conducted with Qwen3-VL-8B. The visual encoder and the base language model are frozen throughout training, and LoRA \cite{hu2022lora} modules are inserted into the language decoder. We set the coordinate quantization resolution $K$ to 1000.
RRL-HOI is trained in three stages. In Stage 1, we train the initial triplet generation adapter for 2 epochs with a batch size of 8 and a learning rate of $1\times10^{-5}$. In Stage 2, we freeze the Stage-1 adapter and train the reflection adapter for 1 epoch on automatically constructed edit-instruction data, using batch size 8, learning rate $2\times10^{-5}$, and gradient clipping with a maximum norm of 1.0. In Stage 3, we optimize only the reflection adapter with GRPO for 1 epoch, sampling $G=4$ reflection trajectories per input. The learning rate is $1\times10^{-6}$, the clipping coefficient $\epsilon_c$ is 0.2, and the KL coefficient $\beta_{\mathrm{KL}}$ is 0.01.
During inference, we use greedy decoding with a maximum output length of 1024 tokens. All experiments are implemented on 4 NVIDIA A100 GPUs. More implementation details are provided in Appendix~\ref{app:impl_details}.

\subsection{Comparisons with State-of-the-Art Methods}
\label{sec:sota_comparison}

Among detector-free OV-HOI detection methods, ImagineAgent~\cite{yuan2026if} is the closest MLLM-based baseline. It improves OV-HOI reasoning by constructing CoT-style reasoning data, invoking external tools such as retrieval, cropping, outpainting, and viewpoint transformation, and fine-tuning the MLLM with full-parameter training. In contrast, our RRL-HOI is more efficient: it freezes the base MLLM, trains only lightweight LoRA adapters, and automatically constructs edit-instruction supervision from initial triplet predictions and ground-truth annotations. Thus, RRL-HOI avoids both full-parameter fine-tuning and costly CoT data construction, while directly optimizing structured box-level HOI revision.

\textbf{HICO-DET.}
As shown in Table~\ref{tab:hico-det}, we compare RRL-HOI with representative zero-shot HOI methods and recent open-vocabulary HOI methods on HICO-DET. Compared with previous detector-free OV-HOI approaches, RRL-HOI achieves clear improvements across unseen, seen, and full categories. Under the same Qwen2.5-VL-7B backbone as ImagineAgent, RRL-HOI obtains 32.05\%, 35.59\%, and 34.81\% mAP on unseen, seen, and full categories, respectively, outperforming ImagineAgent by 2.34\%, 6.82\%, and 5.85\%. With Qwen3-VL-8B, RRL-HOI further improves to 33.28\%, 37.93\%, and 36.90\%, surpassing the strongest previous detector-free method by 3.57\%, 6.94\%, and 7.27\%. These results show that our reflective revision mechanism achieves stronger box-grounded HOI prediction without relying on external detector proposals or heavy full-parameter training.

\textbf{SWIG-HOI.}
We further evaluate RRL-HOI on the more diverse SWIG-HOI benchmark. As shown in Table~\ref{tab:swig-hoi}, RRL-HOI consistently outperforms previous SOTA methods on non-rare, rare, unseen, and full categories. With Qwen2.5-VL-7B as the backbone, RRL-HOI achieves 28.73\%, 22.64\%, 17.79\%, and 22.86\% mAP, improving over ImagineAgent by 5.84\%, 4.62\%, 5.26\%, and 5.11\%, respectively. With Qwen3-VL-8B, RRL-HOI further reaches 30.71\%, 25.58\%, 19.94\%, and 25.37\% mAP. The consistent gains, especially on rare and unseen categories, indicate that reward-driven executable reflection provides an efficient and effective way to convert MLLM knowledge into reliable open-vocabulary HOI predictions.

Overall, RRL-HOI achieves stronger performance with a more efficient training paradigm. By replacing complex CoT/tool-augmented data construction with automatically generated executable edits, RRL-HOI can correct coupled localization-semantic errors and suppress language-prior hallucinations, leading to more accurate and generalizable OV-HOI detection.

\begin{table*}[t]
  \centering
  \setlength{\tabcolsep}{3pt}
  \renewcommand{\arraystretch}{1.05}

  \begin{minipage}[t]{0.48\textwidth}
    \centering
    \caption{Comparison of our RRL-HOI with state-of-the-art methods on the HICO-DET dataset.}
    \resizebox{\linewidth}{!}{
      \begin{tabular}{@{}lcccc@{}}
        \toprule
        Method & {\makecell[c]{Pretrained \\ Detector}} & Unseen & Seen & Full \\
        \midrule
        FCL~\cite{hou2021detecting}~\scriptsize({CVPR'21}) 
        & \ding{51} & 13.16 & 24.23 & 22.01 \\
        SCL~\cite{hou2022discovering}~\scriptsize({ECCV'2022}) 
        & \ding{51} & 19.07 & 30.39 & 28.08 \\
        GEN-VLKT~\cite{liao2022gen}~\scriptsize({CVPR'2022}) 
        & \ding{51} & 21.36 & 32.91 & 30.56 \\
        OpenCat~\cite{zheng2023open}~\scriptsize({CVPR'2023}) 
        & \ding{51} & 21.46 & 33.86 & 31.38 \\
        HOICLIP~\cite{ning2023hoiclip}~\scriptsize({CVPR'2023}) 
        & \ding{51} & 23.48 & 34.47 & 32.26 \\
        \midrule
        THID~\cite{wang2022learning}~\scriptsize({CVPR'2022}) 
        & \ding{55} & 15.53 & 24.32 & 22.38 \\
        CMD-SE~\cite{lei2024exploring}~\scriptsize({CVPR'2024}) 
        & \ding{55} & 16.70 & 23.95 & 22.35 \\
        INP-CC~\cite{lei2025open}~\scriptsize({ICCV'2025}) 
        & \ding{55} & 17.38 & 24.74 & 23.12 \\
        SGC-Net~\cite{lin2025sgc}~\scriptsize({CVPR'2025}) 
        & \ding{55} & 23.27 & 28.34 & 27.22 \\
        SD-IF~\cite{xu2026learning}~\scriptsize({CVPR'2026}) 
        & \ding{55} & 28.01 & 30.09 & 29.63 \\
        ImagineAgent (Qwen2.5-VL-7B)~\cite{yuan2026if}  
        & \ding{55} & 29.71 & 28.77 & 28.96 \\
        \rowcolor{green!6}
        \textbf{RRL-HOI (Qwen2.5-VL-7B)} 
        & \ding{55} & \underline{32.05} & \underline{35.59} & \underline{34.81} \\
        \rowcolor{green!6}
        \textbf{RRL-HOI (Qwen3-VL-8B)}  
        & \ding{55} & \textbf{33.28} & \textbf{37.93} & \textbf{36.90} \\
        \bottomrule
      \end{tabular}
    }
    \label{tab:hico-det}
  \end{minipage}
  \hfill
  \begin{minipage}[t]{0.48\textwidth}
    \centering
    \caption{Comparison of our RRL-HOI with state-of-the-art methods on the SWIG-HOI dataset.}
    \resizebox{\linewidth}{!}{
      \begin{tabular}{@{}lcccc@{}}
        \toprule
        Method & Non-rare & Rare & Unseen & Full \\
        \midrule
        CHOID~\cite{wang2021discovering}~\scriptsize({ICCV'2021}) 
        & 10.93 & 6.63 & 2.64 & 6.64 \\
        QPIC~\cite{tamura2021qpic}~\scriptsize({CVPR'2021}) 
        & 16.95 & 10.84 & 6.21 & 11.12 \\
        GEN-VLKT~\cite{liao2022gen}~\scriptsize({CVPR'2022}) 
        & 20.91 & 10.41 & -- & 10.87 \\
        MP-HOI~\cite{yang2024open}~\scriptsize({CVPR'2024}) 
        & 20.28 & 14.78 & -- & 12.61 \\
        \midrule
        THID~\cite{wang2022learning}~\scriptsize({CVPR'2022}) 
        & 17.67 & 12.82 & 10.04 & 13.26 \\
        CMD-SE~\cite{lei2024exploring}~\scriptsize({CVPR'2024}) 
        & 21.46 & 14.64 & 10.70 & 15.26 \\
        INP-CC~\cite{lei2025open}~\scriptsize({ICCV'2025}) 
        & 22.84 & 16.74 & 11.02 & 16.74 \\
        SGC-Net~\cite{lin2025sgc}~\scriptsize({CVPR'2025}) 
        & 23.67 & 16.55 & 12.46 & 17.20 \\
        SD-IF~\cite{xu2026learning}~\scriptsize({CVPR'2026}) 
        & 25.01 & 18.86 & 15.57 & 19.48 \\
        ImagineAgent (Qwen2.5-VL-7B)~\cite{yuan2026if} 
        & 22.89 & 18.02 & 12.53 & 17.75 \\
        \rowcolor{green!6}
        \textbf{RRL-HOI (Qwen2.5-VL-7B)} 
        & \underline{28.73} & \underline{22.64} & \underline{17.79} & \underline{22.86} \\
        \rowcolor{green!6}
        \textbf{RRL-HOI (Qwen3-VL-8B)} 
        & \textbf{30.71} & \textbf{25.58} & \textbf{19.94} & \textbf{25.37} \\
        \bottomrule
      \end{tabular}
      }
    \label{tab:swig-hoi}
  \end{minipage}

  \vspace{-5pt}
\end{table*}

\begin{table*}[t]
  \centering
  \small
  \setlength{\tabcolsep}{5pt}
  \renewcommand{\arraystretch}{1.08}
  \caption{Ablation studies of RRL-HOI on the SWIG-HOI dataset. 
SFT denotes Initial Triplet Generation via Supervised Fine-Tuning, EIT denotes Structured Triplet Reflection via Edit Instruction Tuning, and GRPO denotes Reflective Policy Optimization via GRPO. 
}
  \begin{minipage}[t]{0.48\textwidth}
    \centering
    (a) Overall Model Framework Design\\[2pt]
    \resizebox{0.95\linewidth}{!}{
    \begin{tabular}{@{}lcccc@{}}
      \toprule
      Method & Non-rare & Rare & Unseen & Full \\
      \midrule
      \textit{Base} & 4.79 & 10.61 & 5.26 & 7.89 \\
      \textit{Base}$+$ SFT & 22.08 & 13.17 & 5.69 & 13.39 \\
      \textit{Base}$+$ SFT$+$ EIT & 27.49 & 21.85 & 15.73 & 21.64 \\
      \rowcolor{blue!6}
      \textit{Base}$+$ SFT$+$ EIT$+$GRPO & \textbf{30.71} & \textbf{25.58} & \textbf{19.94} & \textbf{25.37} \\
      \bottomrule
    \end{tabular}}
  \end{minipage}
  \hfill
  \begin{minipage}[t]{0.48\textwidth}
    \centering
    (b) Comparison of Different Reflection Formats\\[2pt]
    \resizebox{0.95\linewidth}{!}{
    \begin{tabular}{@{}lcccc@{}}
      \toprule
      Method & Non-rare & Rare & Unseen & Full \\
      \midrule
      Initial Prediction & 22.08 & 13.17 & 5.69 & 13.39 \\
      Free-form Reflection & 23.91 & 12.85 & 7.49 & 14.11 \\
      Structured Triplet Regeneration & 25.88 & 17.60 & 12.45 & 18.26 \\
      \rowcolor{blue!6}
      \textbf{Executable Edit Reflection} & \textbf{27.49} & \textbf{21.85} & \textbf{15.73} & \textbf{21.64} \\
      \bottomrule
    \end{tabular}}
  \end{minipage}

  \vspace{6pt}

    \begin{minipage}[t]{0.48\textwidth}
    \centering
    (c) Comparison of Different Edit Types\\[2pt]
    \resizebox{0.95\linewidth}{!}{
    \begin{tabular}{@{}ccccccc@{}}
      \toprule
      Box & Pair & Action & Non-rare & Rare & Unseen & Full \\
      \midrule
      \ding{55} & \ding{55} & \ding{55} & 22.08 & 13.17 & 5.69 & 13.39 \\
      \ding{51} & \ding{55} & \ding{55} & 23.61 & 14.52 & 7.34 & 14.86 \\
      \ding{55} & \ding{51} & \ding{55} & 23.28 & 14.11 & 6.98 & 14.48 \\
      \ding{55} & \ding{55} & \ding{51} & 24.35 & 16.97 & 10.42 & 17.06 \\
      \ding{51} & \ding{51} & \ding{55} & 24.76 & 15.83 & 8.65 & 16.13 \\
      \ding{55} & \ding{51} & \ding{51} & 25.92 & 19.34 & 13.87 & 19.51 \\
      \rowcolor{blue!6}
      \ding{51} & \ding{51} & \ding{51} 
      & \textbf{27.49} & \textbf{21.85} & \textbf{15.73} & \textbf{21.64} \\
      \bottomrule
    \end{tabular}}
  \end{minipage}
  \hfill
  \begin{minipage}[t]{0.48\textwidth}
    \centering
    (d) Comparison of Different Reward Designs\\[2pt]
    \resizebox{0.95\linewidth}{!}{
    \begin{tabular}{@{}lcccc@{}}
      \toprule
      Method & Non-rare & Rare & Unseen & Full \\
      \midrule
      w/o Localization $R_{\mathrm{box}}$ & 28.84 & 23.71 & 18.42 & 23.59 \\
      w/o Pair $R_{\mathrm{pair}}$ & 28.55 & 23.08 & 17.91 & 23.07 \\
      w/o Interaction $R_{\mathrm{act}}$ & 29.26 & 22.64 & 16.80 & 22.73 \\
      w/o Consistency $R_{\mathrm{cons}}$ & 29.78 & 24.39 & 18.73 & 24.24 \\
      w/o Invalid $P_{\mathrm{invalid}}$ & 29.35 & 24.12 & 18.54 & 23.95 \\
      w/o Over-editing $P_{\mathrm{over}}$ & 29.61 & 24.80 & 18.91 & 24.46 \\
      \rowcolor{blue!6}
      \textbf{RRL-HOI (Ours)} & \textbf{30.71} & \textbf{25.58} & \textbf{19.94} & \textbf{25.37} \\
      \bottomrule
    \end{tabular}}
  \end{minipage}
  \label{tab:ablation_all}
  \vspace{-10pt}
\end{table*}

\subsection{Ablation Studies}
\label{sec:ablation}
To analyze the effectiveness of different designs in RRL-HOI, we conduct comprehensive ablation studies on the SWIG-HOI dataset. As shown in Table~\ref{tab:ablation_all}, we evaluate the proposed framework from four aspects: the overall training pipeline, the reflection format, the executable edit space, and the verifiable reward design. Additional hyperparameter ablations are provided in Appendix~\ref{app:additional_ablation}. Beyond these ablations, Appendices~\ref{app:grpo_isolation}--\ref{app:blind_study} provide further controlled analyses: an equal-budget continued-training control and a prediction-transition study that isolate the contribution of GRPO, a same-family backbone-scaling study and a parameter-matched shared-versus-separate adapter ablation, and a ground-truth-blind visual-support evaluation that separates improved visual grounding from mere annotation alignment. We also clarify that $P_{\mathrm{invalid}}$ is an executability constraint rather than a semantic compatibility whitelist.

\textbf{Overall Model Framework Design.}
As shown in Table~\ref{tab:ablation_all} (a), directly applying the base MLLM to OV-HOI detection yields limited performance, with only 7.89\% mAP on the full set. After introducing SFT, the full mAP improves from 7.89\% to 13.39\%, indicating that supervised fine-tuning is essential for adapting the MLLM to generate parseable box-grounded HOI triplets. When further adding EIT, the model achieves 27.49\%, 21.85\%, 15.73\%, and 21.64\% mAP on non-rare, rare, unseen, and full categories, respectively. This demonstrates that structured edit supervision effectively enhances the model's ability to revise localization, human-object binding, and interaction semantics. Finally, GRPO further improves the full mAP from 21.64\% to 25.37\%, with consistent gains across all splits. These results validate the effectiveness of the proposed three-stage verify-and-revise training pipeline.

\textbf{Comparison of Different Reflection Formats.}
Table~\ref{tab:ablation_all} (b) compares different reflection formats under the same initial SFT predictions. Free-form reflection brings only limited improvement, increasing the full mAP from 13.39\% to 14.11\%. This suggests that natural-language self-reflection is insufficient for reliable structured HOI revision, since the model may produce plausible explanations without making valid box-level corrections. In contrast, structured triplet regeneration further improves the full mAP to 18.26\%, showing that enforcing a structured output format benefits HOI prediction. However, it still underperforms executable edit reflection, which achieves 21.64\% full mAP. This indicates that revising initial predictions through explicit edit operations is more stable than regenerating complete triplets from scratch. Therefore, the proposed executable edit reflection provides a more suitable self-correction format for structured OV-HOI detection.

\textbf{Comparison of Different Edit Types.}
Table~\ref{tab:ablation_all} (c) analyzes the contribution of each executable edit type. Without edits, the model reduces to the SFT-only baseline with 13.39\% full mAP. Box and pair edits bring moderate gains, while action edits provide a larger improvement, especially increasing unseen mAP from 5.69\% to 10.42\%, indicating their importance for open-vocabulary generalization. Combining pair and action edits further improves full mAP to 19.51\%, showing their complementarity. The best result, 21.64\% full mAP, is achieved when box, pair, and action edits are all enabled, confirming that the three edit types jointly form an effective executable revision space.

\textbf{Comparison of Different Reward Designs.}
Table~\ref{tab:ablation_all} (d) evaluates the reward components in GRPO. Removing the localization, pair, or interaction reward consistently degrades performance, and the largest unseen mAP drop, from 19.94\% to 16.80\%, occurs when $R_{act}$ is removed, highlighting the role of interaction-level verification in suppressing unsupported semantic predictions. Removing the consistency reward or penalty terms also reduces performance, indicating that edit consistency, output validity, and over-editing control are important for stable reflection. The full reward design achieves the best results across all metrics, validating the effectiveness of the verifiable reward formulation.

\begin{figure}[t]
\centering
\includegraphics[width=0.95\linewidth]{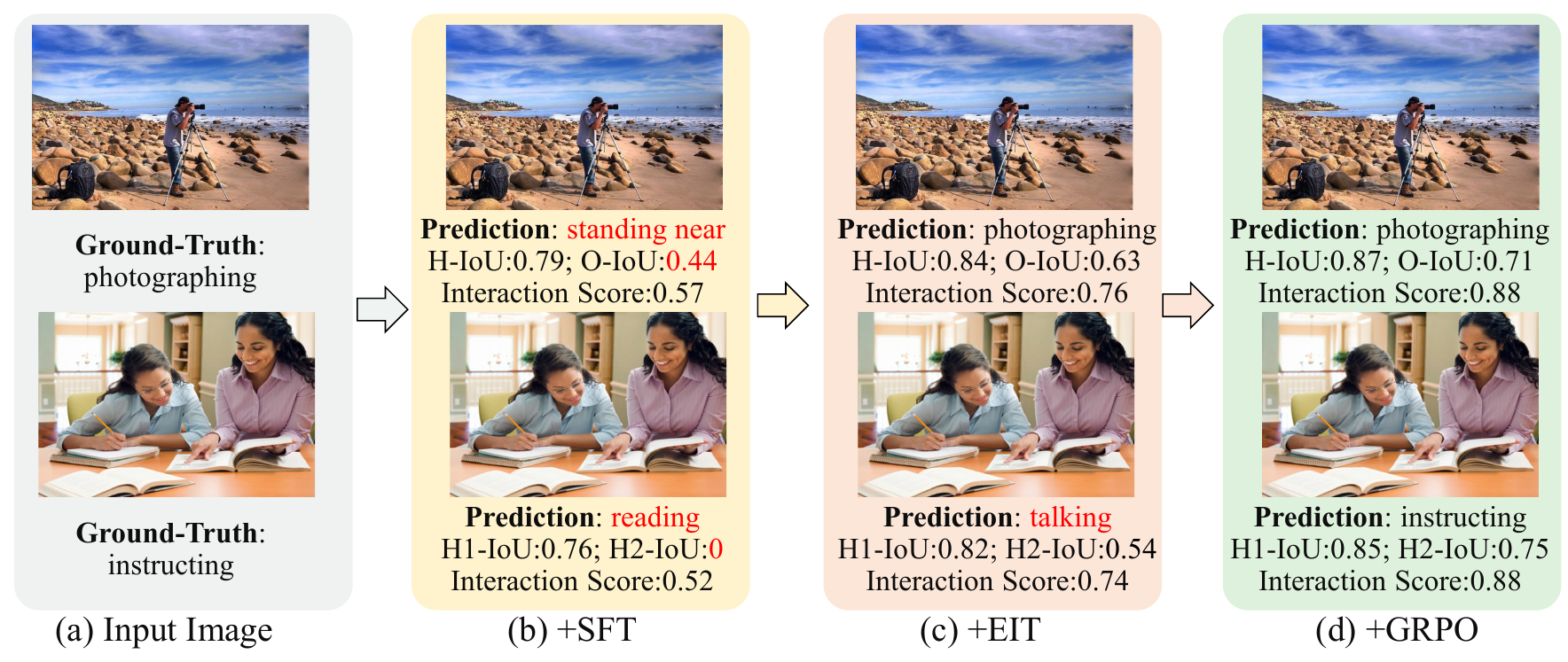}
\caption{
\textbf{Qualitative prediction evolution of RRL-HOI.} 
We visualize two representative examples from the initial SFT prediction to the EIT-refined prediction and the final GRPO-optimized prediction. 
For the \textbf{photographing} example, the SFT model produces a weak spatial relation with inaccurate object grounding, while EIT corrects the interaction verb and improves the object localization. 
For the \textbf{instructing} example, the initial prediction focuses on a local reading-related cue and misses the instructed person, and EIT partially corrects the interaction through structured reflection. 
GRPO further improves both examples by favoring edits with better localization, pair binding, and interaction correctness. 
}
\vspace{-12pt}
\label{fig:qualitative_results}
\end{figure}

\subsection{Qualitative Results}
\label{sec:qualitative_results}
Figure~\ref{fig:qualitative_results} shows the progressive prediction evolution of RRL-HOI on two representative cases. In the photographing example, the SFT model predicts the weak relation ``standing near'' with inaccurate object grounding, while EIT corrects the action to ``photographing'' and improves the object IoU from 0.44 to 0.63; GRPO further raises the human/object IoUs to 0.87/0.71 and increases the interaction score to 0.88. In the instructing example, the SFT model is biased toward the local reading cue and fails to bind the second human target, resulting in an H2-IoU of 0. EIT partially recovers the two-person interaction structure but still predicts ``talking'', whereas GRPO finally revises the interaction to ``instructing'' and improves H2-IoU to 0.75. These results demonstrate that executable reflection progressively corrects localization, pair binding, and interaction semantics, while GRPO further favors edits that lead to higher-quality HOI predictions.

\section{Conclusion}

In this paper, we introduced RRL-HOI, a reflective reinforcement learning framework for open-vocabulary HOI detection. RRL-HOI reformulates MLLM-based HOI prediction from single-step triplet generation into a structured verify-and-revise process. It first generates box-grounded initial triplets, then revises them with executable edits over localization, pair binding, and interaction semantics, and finally optimizes the reflection policy with GRPO under verifiable rewards. This design enables the model to correct coupled localization-semantic errors and reduce visually unsupported language-prior hallucinations. Experiments on HICO-DET and SWIG-HOI show that RRL-HOI consistently outperforms prior methods, while ablation studies validate the effectiveness of the three-stage pipeline, executable edit space, and reward design. These results demonstrate that reward-driven reflection is an effective mechanism for bridging general multimodal understanding and precise structured interaction detection. Controlled analyses in the appendix further isolate the contribution of GRPO under an equal-budget control, verify that the gains are not a model-scale artifact, and distinguish reduced visually unsupported predictions from mere annotation alignment.

\section*{Acknowledgment}
This work was supported by the National Natural Science Foundation of China (NSFC) under Grant 62476260, 62225207 and 62436008, the Fundamental Research Funds for the Central Universities under Grant WK2100000057, and the CCF-1688 Yuanbao Cooperation Fund under Grant No. 2025006.

\bibliographystyle{plainnat}
\bibliography{references}

@String(ECCV= {Eur. Conf. Comput. Vis.})

@String(ICLR = {Int. Conf. Learn. Represent.})

@String(AAAI = {AAAI})

@String(ECCV  = {ECCV})

@String(ICLR  = {ICLR})

@article{liu2026mamba,
  title={Mamba-Driven Comprehensive Context Learning for Zero-Shot HOI Detection},
  author={Liu, Jiawei and Xu, Yongchao and Tao, Sen and Qi, Yuexuan and Zha, Zheng-Jun},
  journal={International Journal of Computer Vision},
  volume={134},
  number={1},
  pages={10},
  year={2026},
  publisher={Springer}
}

@inproceedings{xu2025hoimamba,
  title={Hoimamba: Efficient mamba-based disentangled progressive learning for hoi detection},
  author={Xu, Yongchao and Liu, Jiawei and Tao, Sen and Zhang, Qiang and Zha, Zheng-Jun},
  booktitle={Proceedings of the AAAI Conference on Artificial Intelligence},
  volume={39},
  number={9},
  pages={8987--8995},
  year={2025}
}

@inproceedings{liu2025visual,
  title={Visual-rft: Visual reinforcement fine-tuning},
  author={Liu, Ziyu and Sun, Zeyi and Zang, Yuhang and Dong, Xiaoyi and Cao, Yuhang and Duan, Haodong and Lin, Dahua and Wang, Jiaqi},
  booktitle={Proceedings of the IEEE/CVF International Conference on Computer Vision},
  pages={2034--2044},
  year={2025}
}

@inproceedings{liao2020ppdm,
  title={Ppdm: Parallel point detection and matching for real-time human-object interaction detection},
  author={Liao, Yue and Liu, Si and Wang, Fei and Chen, Yanjie and Qian, Chen and Feng, Jiashi},
  booktitle={Proceedings of the IEEE/CVF Conference on Computer Vision and Pattern Recognition},
  pages={482--490},
  year={2020}
}

@inproceedings{radford2021learning,
  title={Learning transferable visual models from natural language supervision},
  author={Radford, Alec and Kim, Jong Wook and Hallacy, Chris and Ramesh, Aditya and Goh, Gabriel and Agarwal, Sandhini and Sastry, Girish and Askell, Amanda and Mishkin, Pamela and Clark, Jack and others},
  booktitle={International conference on machine learning},
  pages={8748--8763},
  year={2021},
  organization={PMLR}
}

@inproceedings{liao2022gen,
  title={Gen-vlkt: Simplify association and enhance interaction understanding for hoi detection},
  author={Liao, Yue and Zhang, Aixi and Lu, Miao and Wang, Yongliang and Li, Xiaobo and Liu, Si},
  booktitle={Proceedings of the IEEE/CVF Conference on Computer Vision and Pattern Recognition},
  pages={20123--20132},
  year={2022}
}

@inproceedings{ning2023hoiclip,
  title={Hoiclip: Efficient knowledge transfer for hoi detection with vision-language models},
  author={Ning, Shan and Qiu, Longtian and Liu, Yongfei and He, Xuming},
  booktitle={Proceedings of the IEEE/CVF Conference on Computer Vision and Pattern Recognition},
  pages={23507--23517},
  year={2023}
}

@inproceedings{zheng2023open,
  title={Open-category human-object interaction pre-training via language modeling framework},
  author={Zheng, Sipeng and Xu, Boshen and Jin, Qin},
  booktitle={Proceedings of the IEEE/CVF Conference on Computer Vision and Pattern Recognition},
  pages={19392--19402},
  year={2023}
}

@inproceedings{lei2024exploring,
  title={Exploring the Potential of Large Foundation Models for Open-Vocabulary HOI Detection},
  author={Lei, Ting and Yin, Shaofeng and Liu, Yang},
  booktitle={Proceedings of the IEEE/CVF Conference on Computer Vision and Pattern Recognition},
  pages={16657--16667},
  year={2024}
}

@article{brown2020language,
  title={Language models are few-shot learners},
  author={Brown, Tom B},
  journal={arXiv preprint arXiv:2005.14165},
  year={2020}
}

@inproceedings{biderman2023pythia,
  title={Pythia: A suite for analyzing large language models across training and scaling},
  author={Biderman, Stella and Schoelkopf, Hailey and Anthony, Quentin Gregory and Bradley, Herbie and O’Brien, Kyle and Hallahan, Eric and Khan, Mohammad Aflah and Purohit, Shivanshu and Prashanth, USVSN Sai and Raff, Edward and others},
  booktitle={International Conference on Machine Learning},
  pages={2397--2430},
  year={2023},
  organization={PMLR}
}

@inproceedings{zhang2022efficient,
  title={Efficient two-stage detection of human-object interactions with a novel unary-pairwise transformer},
  author={Zhang, Frederic Z and Campbell, Dylan and Gould, Stephen},
  booktitle={Proceedings of the IEEE/CVF Conference on Computer Vision and Pattern Recognition},
  pages={20104--20112},
  year={2022}
}

@article{driess2023palm,
  title={Palm-e: An embodied multimodal language model},
  author={Driess, Danny and Xia, Fei and Sajjadi, Mehdi SM and Lynch, Corey and Chowdhery, Aakanksha and Ichter, Brian and Wahid, Ayzaan and Tompson, Jonathan and Vuong, Quan and Yu, Tianhe and others},
  journal={arXiv preprint arXiv:2303.03378},
  year={2023}
}

@inproceedings{wang2022learning,
  title={Learning transferable human-object interaction detector with natural language supervision},
  author={Wang, Suchen and Duan, Yueqi and Ding, Henghui and Tan, Yap-Peng and Yap, Kim-Hui and Yuan, Junsong},
  booktitle={Proceedings of the IEEE/CVF Conference on Computer Vision and Pattern Recognition},
  pages={939--948},
  year={2022}
}

@article{liu2023visual,
  title={Visual instruction tuning},
  author={Liu, Haotian and Li, Chunyuan and Wu, Qingyang and Lee, Yong Jae},
  journal={Advances in neural information processing systems},
  volume={36},
  pages={34892--34916},
  year={2023}
}

@article{zhu2023minigpt,
  title={Minigpt-4: Enhancing vision-language understanding with advanced large language models},
  author={Zhu, Deyao and Chen, Jun and Shen, Xiaoqian and Li, Xiang and Elhoseiny, Mohamed},
  journal={arXiv preprint arXiv:2304.10592},
  year={2023}
}

@article{dai2023instructblip,
  title={Instructblip: Towards general-purpose vision-language models with instruction tuning},
  author={Dai, Wenliang and Li, Junnan and Li, Dongxu and Tiong, Anthony and Zhao, Junqi and Wang, Weisheng and Li, Boyang and Fung, Pascale N and Hoi, Steven},
  journal={Advances in neural information processing systems},
  volume={36},
  pages={49250--49267},
  year={2023}
}

@article{wang2024qwen2,
  title={Qwen2-vl: Enhancing vision-language model's perception of the world at any resolution},
  author={Wang, Peng and Bai, Shuai and Tan, Sinan and Wang, Shijie and Fan, Zhihao and Bai, Jinze and Chen, Keqin and Liu, Xuejing and Wang, Jialin and Ge, Wenbin and others},
  journal={arXiv preprint arXiv:2409.12191},
  year={2024}
}

@article{2025Qwen2,
  title={Qwen2.5-VL Technical Report},
  author={ Bai, Shuai  and  Chen, Keqin  and  Liu, Xuejing  and  Wang, Jialin  and  Ge, Wenbin  and  Song, Sibo  and  Dang, Kai  and  Wang, Peng  and  Wang, Shijie  and  Tang, Jun },
  year={2025},
}

@article{bai2025qwen3,
  title={Qwen3-vl technical report},
  author={Bai, Shuai and Cai, Yuxuan and Chen, Ruizhe and Chen, Keqin and Chen, Xionghui and Cheng, Zesen and Deng, Lianghao and Ding, Wei and Gao, Chang and Ge, Chunjiang and others},
  journal={arXiv preprint arXiv:2511.21631},
  year={2025}
}

@article{jaech2024openai,
  title={Openai o1 system card},
  author={Jaech, Aaron and Kalai, Adam and Lerer, Adam and Richardson, Adam and El-Kishky, Ahmed and Low, Aiden and Helyar, Alec and Madry, Aleksander and Beutel, Alex and Carney, Alex and others},
  journal={arXiv preprint arXiv:2412.16720},
  year={2024}
}

@article{guo2025deepseek,
  title={Deepseek-r1: Incentivizing reasoning capability in llms via reinforcement learning},
  author={Guo, Daya and Yang, Dejian and Zhang, Haowei and Song, Junxiao and Wang, Peiyi and Zhu, Qihao and Xu, Runxin and Zhang, Ruoyu and Ma, Shirong and Bi, Xiao and others},
  journal={arXiv preprint arXiv:2501.12948},
  year={2025}
}

@article{team2025kimi,
  title={Kimi k1. 5: Scaling reinforcement learning with llms},
  author={Team, Kimi and Du, Angang and Gao, Bofei and Xing, Bowei and Jiang, Changjiu and Chen, Cheng and Li, Cheng and Xiao, Chenjun and Du, Chenzhuang and Liao, Chonghua and others},
  journal={arXiv preprint arXiv:2501.12599},
  year={2025}
}

@article{kumar2024training,
  title={Training language models to self-correct via reinforcement learning},
  author={Kumar, Aviral and Zhuang, Vincent and Agarwal, Rishabh and Su, Yi and Co-Reyes, John D and Singh, Avi and Baumli, Kate and Iqbal, Shariq and Bishop, Colton and Roelofs, Rebecca and others},
  journal={arXiv preprint arXiv:2409.12917},
  year={2024}
}

@article{zhou2024mitigating,
  title={Mitigating modality prior-induced hallucinations in multimodal large language models via deciphering attention causality},
  author={Zhou, Guanyu and Yan, Yibo and Zou, Xin and Wang, Kun and Liu, Aiwei and Hu, Xuming},
  journal={arXiv preprint arXiv:2410.04780},
  year={2024}
}

@article{zhang2024cross,
  title={Cross-modal consistency in multimodal large language models},
  author={Zhang, Xiang and Li, Senyu and Shi, Ning and Hauer, Bradley and Wu, Zijun and Kondrak, Grzegorz and Abdul-Mageed, Muhammad and Lakshmanan, Laks VS},
  journal={arXiv preprint arXiv:2411.09273},
  year={2024}
}

@article{shao2024deepseekmath,
  title={Deepseekmath: Pushing the limits of mathematical reasoning in open language models},
  author={Shao, Zhihong and Wang, Peiyi and Zhu, Qihao and Xu, Runxin and Song, Junxiao and Bi, Xiao and Zhang, Haowei and Zhang, Mingchuan and Li, YK and Wu, Yang and others},
  journal={arXiv preprint arXiv:2402.03300},
  year={2024}
}

@inproceedings{zhang2024groundhog,
  title={Groundhog: Grounding large language models to holistic segmentation},
  author={Zhang, Yichi and Ma, Ziqiao and Gao, Xiaofeng and Shakiah, Suhaila and Gao, Qiaozi and Chai, Joyce},
  booktitle={Proceedings of the IEEE/CVF conference on computer vision and pattern recognition},
  pages={14227--14238},
  year={2024}
}

@inproceedings{yin2025rod,
  title={Rod-mllm: Towards more reliable object detection in multimodal large language models},
  author={Yin, Heng and Ren, Yuqiang and Yan, Ke and Ding, Shouhong and Hao, Yongtao},
  booktitle={Proceedings of the Computer Vision and Pattern Recognition Conference},
  pages={14358--14368},
  year={2025}
}

@inproceedings{lai2024lisa,
  title={Lisa: Reasoning segmentation via large language model},
  author={Lai, Xin and Tian, Zhuotao and Chen, Yukang and Li, Yanwei and Yuan, Yuhui and Liu, Shu and Jia, Jiaya},
  booktitle={Proceedings of the IEEE/CVF conference on computer vision and pattern recognition},
  pages={9579--9589},
  year={2024}
}

@article{chen2024multi,
  title={Multi-object hallucination in vision language models},
  author={Chen, Xuweiyi and Ma, Ziqiao and Zhang, Xuejun and Xu, Sihan and Yang, Jianing and Fouhey, David F and Chai, Joyce and Qian, Shengyi},
  journal={Advances in Neural Information Processing Systems},
  volume={37},
  pages={44393--44418},
  year={2024}
}

@article{hu2022lora,
  title={Lora: Low-rank adaptation of large language models.},
  author={Hu, Edward J and Shen, Yelong and Wallis, Phillip and Allen-Zhu, Zeyuan and Li, Yuanzhi and Wang, Shean and Wang, Liang and Chen, Weizhu and others},
  journal={Iclr},
  volume={1},
  number={2},
  pages={3},
  year={2022}
}

@article{yuan2026if,
  title={What if agents could imagine? reinforcing open-vocabulary hoi comprehension through generation},
  author={Yuan, Zhenlong and Qu, Xiangyan and Tang, Jing and Chen, Rui and Sun, Lei and Chen, Ruidong and Yu, Hongwei and Qian, Chengxuan and Chu, Xiangxiang and Li, Shuo and others},
  journal={arXiv preprint arXiv:2602.11499},
  year={2026}
}

@article{iyer2022opt,
  title={Opt-iml: Scaling language model instruction meta learning through the lens of generalization},
  author={Iyer, Srinivasan and Lin, Xi Victoria and Pasunuru, Ramakanth and Mihaylov, Todor and Simig, Daniel and Yu, Ping and Shuster, Kurt and Wang, Tianlu and Liu, Qing and Koura, Punit Singh and others},
  journal={arXiv preprint arXiv:2212.12017},
  year={2022}
}

@inproceedings{tamura2021qpic,
  title={Qpic: Query-based pairwise human-object interaction detection with image-wide contextual information},
  author={Tamura, Masato and Ohashi, Hiroki and Yoshinaga, Tomoaki},
  booktitle={Proceedings of the IEEE/CVF Conference on Computer Vision and Pattern Recognition},
  pages={10410--10419},
  year={2021}
}

@inproceedings{hou2021detecting,
  title={Detecting human-object interaction via fabricated compositional learning},
  author={Hou, Zhi and Yu, Baosheng and Qiao, Yu and Peng, Xiaojiang and Tao, Dacheng},
  booktitle={Proceedings of the IEEE/CVF Conference on Computer Vision and Pattern Recognition},
  pages={14646--14655},
  year={2021}
}

@inproceedings{wang2021discovering,
  title={Discovering human interactions with large-vocabulary objects via query and multi-scale detection},
  author={Wang, Suchen and Yap, Kim-Hui and Ding, Henghui and Wu, Jiyan and Yuan, Junsong and Tan, Yap-Peng},
  booktitle={Proceedings of the IEEE/CVF International Conference on Computer Vision},
  pages={13475--13484},
  year={2021}
}

@inproceedings{chao2018learning,
  title={Learning to detect human-object interactions},
  author={Chao, Yu-Wei and Liu, Yunfan and Liu, Xieyang and Zeng, Huayi and Deng, Jia},
  booktitle={2018 ieee winter conference on applications of computer vision (wacv)},
  pages={381--389},
  year={2018},
  organization={IEEE}
}

@inproceedings{kim2023relational,
  title={Relational context learning for human-object interaction detection},
  author={Kim, Sanghyun and Jung, Deunsol and Cho, Minsu},
  booktitle={Proceedings of the IEEE/CVF Conference on Computer Vision and Pattern Recognition},
  pages={2925--2934},
  year={2023}
}

@inproceedings{kim2022mstr,
  title={Mstr: Multi-scale transformer for end-to-end human-object interaction detection},
  author={Kim, Bumsoo and Mun, Jonghwan and On, Kyoung-Woon and Shin, Minchul and Lee, Junhyun and Kim, Eun-Sol},
  booktitle={Proceedings of the IEEE/CVF Conference on Computer Vision and Pattern Recognition},
  pages={19578--19587},
  year={2022}
}

@article{zhang2021mining,
  title={Mining the benefits of two-stage and one-stage hoi detection},
  author={Zhang, Aixi and Liao, Yue and Liu, Si and Lu, Miao and Wang, Yongliang and Gao, Chen and Li, Xiaobo},
  journal={Advances in Neural Information Processing Systems},
  volume={34},
  pages={17209--17220},
  year={2021}
}

@inproceedings{yang2024open,
  title={Open-World Human-Object Interaction Detection via Multi-modal Prompts},
  author={Yang, Jie and Li, Bingliang and Zeng, Ailing and Zhang, Lei and Zhang, Ruimao},
  booktitle={Proceedings of the IEEE/CVF Conference on Computer Vision and Pattern Recognition},
  pages={16954--16964},
  year={2024}
}

@inproceedings{hou2022discovering,
  title={Discovering human-object interaction concepts via self-compositional learning},
  author={Hou, Zhi and Yu, Baosheng and Tao, Dacheng},
  booktitle={European Conference on Computer Vision},
  pages={461--478},
  year={2022},
  organization={Springer}
}

@inproceedings{lin2025sgc,
  title={SGC-Net: Stratified Granular Comparison Network for Open-Vocabulary HOI Detection},
  author={Lin, Xin and Shi, Chong and Yang, Zuopeng and Tang, Haojin and Zhou, Zhili},
  booktitle={Proceedings of the Computer Vision and Pattern Recognition Conference},
  pages={4539--4549},
  year={2025}
}

@inproceedings{lei2025open,
  title={Open-Vocabulary HOI Detection with Interaction-aware Prompt and Concept Calibration},
  author={Lei, Ting and Yin, Shaofeng and Chen, Qingchao and Peng, Yuxin and Liu, Yang},
  booktitle={Proceedings of the IEEE/CVF International Conference on Computer Vision},
  pages={23945--23957},
  year={2025}
}

@inproceedings{li2022blip,
  title={Blip: Bootstrapping language-image pre-training for unified vision-language understanding and generation},
  author={Li, Junnan and Li, Dongxu and Xiong, Caiming and Hoi, Steven},
  booktitle={International conference on machine learning},
  pages={12888--12900},
  year={2022},
  organization={PMLR}
}

@inproceedings{lei2025exploring,
  title={Exploring conditional multi-modal prompts for zero-shot hoi detection},
  author={Lei, Ting},
  booktitle={ECCV},
  pages={1--19},
  year={2024},
  
}

@inproceedings{ulutan2020vsgnet,
  title={Vsgnet: Spatial attention network for detecting human object interactions using graph convolutions},
  author={Ulutan, Oytun and Iftekhar, ASM and Manjunath, Bangalore S},
  booktitle={Proceedings of the IEEE/CVF Conference on Computer Vision and Pattern Recognition},
  pages={13617--13626},
  year={2020}
}

@inproceedings{xu2026learning,
  title={Learning to Diversify and Focus: A Reinforcement Framework for Open-Vocabulary HOI Detection},
  author={Xu, Yongchao and Liu, Jiawei and Wang, Junfeng and Tao, Sen and Jiang, Na and Zha, Zheng-Jun},
  booktitle={Proceedings of the IEEE/CVF Conference on Computer Vision and Pattern Recognition},
  pages={34673--34682},
  year={2026}
}

@article{xu2026videoevolve,
  title={VideoEvolve: Co-Evolving Memory and Retrieval for Long Video Understanding},
  author={Xu, Yongchao and Ye, Bowen and Gan, Jiefeng and Ma, Junkai and Li, Wenzhao and Tao, Sen and Wei, Yi and Liu, Jiawei},
  journal={arXiv preprint arXiv:2610.10183},
  year={2026}
}

@article{ye2026coevo,
  title={CoEvo-Mem: Co-Evolving Retrieval Policy and Memory Bank for LLM Agents},
  author={Ye, Bowen and Xu, Yongchao and Li, Zhijian and Yin, Xiang and Ma, Junkai and Li, Wenzhao},
  journal={arXiv preprint arXiv:2608.01739},
  year={2026}
}

@article{ye2026principles,
  title={Principles that Guide, Actions that Inform: Agent Evolution via Knowledge Abstraction},
  author={Ye, Bowen and Xu, Yongchao and Ma, Junkai and Yin, Xiang and Li, Wenzhao},
  journal={arXiv preprint arXiv:2610.06964},
  year={2026}
}

@article{wang2026learning,
  title={Learning Where to Look: Observation Policy Optimization for Thinking with Images},
  author={Wang, Junfeng and Liu, Jiawei and Xu, Yongchao and Jiang, Tao and Ai, Jiangbo and Zhang, Jin and Wang, Chong and Zhang, Qixing},
  journal={arXiv preprint arXiv:2611.04943},
  year={2026}
}

\clearpage
\appendix

\section{Prompt Templates and Structured Output Schemas}
\label{app:prompts}

This appendix presents the prompt templates and structured output schemas used in RRL-HOI. 
All prompts are designed to constrain the MLLM to produce parseable and executable outputs, rather than free-form textual descriptions. 
This design enables RRL-HOI to transform open-vocabulary HOI detection into a structured generation, reflection, and policy optimization process.

\subsection{Initial Triplet Generation Prompt and Schema}
\label{app:stage1_prompt}

\paragraph{Prompt for Initial Triplet Generation.}
Figure~\ref{fig:stage1_prompt} illustrates the prompt used in the first stage, \textit{Initial Triplet Generation via Supervised Fine-Tuning}. 
This prompt guides the MLLM to directly generate box-level HOI triplets from the input image, including human boxes, object boxes, object categories, interaction verbs, and confidence scores. 
By enforcing a structured JSON output without relying on external proposals or candidate boxes, this prompt establishes the initial localization-interaction space for subsequent reflection.

\paragraph{Schema for Initial Box-Level HOI Triplets.}
Figure~\ref{fig:triplet_schema} shows the structured output schema for the initial HOI triplets. 
The schema explicitly binds each interaction verb to a specific human box and object box, making the prediction directly parseable and preventing the model from producing ungrounded action labels. 
This representation provides the basic unit for triplet-level verification, revision, and evaluation.

\subsection{Structured Triplet Reflection Prompt and Edit Schema}
\label{app:stage2_prompt}

\paragraph{Prompt for Structured Triplet Reflection.}
Figure~\ref{fig:stage2_prompt} presents the prompt used in the second stage, \textit{Structured Triplet Reflection via Edit Instruction Tuning}. 
Given the image and the serialized initial triplets, the prompt instructs the model to verify whether each triplet is visually grounded and to revise it only through executable edit operations. 
This design converts reflection from free-form explanation into structured correction, allowing the model to explicitly address inaccurate boxes, wrong human-object bindings, and visually unsupported interaction labels.

\paragraph{Schema for Executable Reflection Edits.}
Figure~\ref{fig:edit_schema} defines the structured edit schema used by the reflection policy. 
Each edit specifies the target triplet, edit type, operation, and operation-specific arguments. 
This schema ensures that the model's reflection output can be deterministically applied to the initial prediction, enabling verifiable self-correction within the box-level triplet space.

\subsection{GRPO Sampling and Inference Prompt}
\label{app:stage3_prompt}

\paragraph{Prompt for GRPO Sampling and Inference-Time Reflection.}
Figure~\ref{fig:stage3_prompt} shows the prompt used in the third stage, \textit{Reflective Policy Optimization via GRPO}, and also during inference. 
During GRPO training, the prompt is used to sample multiple reflection trajectories for the same initial prediction, enabling group-relative comparison under verifiable rewards. 
During inference, the same prompt generates the final edit sequence. 
This shared prompt format aligns reinforcement optimization with inference-time behavior and encourages the reflection policy to favor edits that improve localization, pair binding, and interaction correctness.

\section{Reward Component Definitions}
\label{app:reward_details}

This section provides the detailed definitions of the reward components used in
Eq.~(\ref{eq:reward}). Given the initial triplet set $\mathcal{T}^{0}$, the
predicted edit sequence $\mathcal{E}$, and the revised triplet set
$\mathcal{T}^{1}=\operatorname{Apply}(\mathcal{T}^{0},\mathcal{E})$, we compute
rewards with respect to the ground-truth triplet set $\mathcal{T}^{\ast}$.

The box improvement reward measures whether the revised triplets achieve better
human and object localization than the initial prediction:
\begin{equation}
R_{\mathrm{box}}
=
Q_{\mathrm{box}}(\mathcal{T}^{1},\mathcal{T}^{\ast})
-
Q_{\mathrm{box}}(\mathcal{T}^{0},\mathcal{T}^{\ast}).
\end{equation}
Here, $Q_{\mathrm{box}}$ evaluates the localization quality of matched human and
object boxes, e.g., by the average IoU between predicted boxes and ground-truth
boxes.

The pair improvement reward measures whether the revised prediction produces
more accurate human-object associations:
\begin{equation}
R_{\mathrm{pair}}
=
Q_{\mathrm{pair}}(\mathcal{T}^{1},\mathcal{T}^{\ast})
-
Q_{\mathrm{pair}}(\mathcal{T}^{0},\mathcal{T}^{\ast}).
\end{equation}
Here, $Q_{\mathrm{pair}}$ evaluates whether the predicted human and object boxes
are correctly bound as an interacting pair.

The action improvement reward measures whether the revised triplets contain more
accurate interaction verbs. Let $\mathcal{M}$ denote the matched 
prediction-ground-truth triplet pairs. We define:
\begin{equation}
R_{\mathrm{act}}
=
\frac{1}{|\mathcal{M}|}
\sum_{(i,j)\in\mathcal{M}}
\left[
\operatorname{F1}(\mathcal{A}_i^{1},\mathcal{A}_j^{\ast})
-
\operatorname{F1}(\mathcal{A}_i^{0},\mathcal{A}_j^{\ast})
\right],
\end{equation}
where $\mathcal{A}_i^{0}$ and $\mathcal{A}_i^{1}$ are the interaction verb sets
before and after reflection, and $\mathcal{A}_j^{\ast}$ is the ground-truth verb
set. The set-level F1 is computed as:
\begin{equation}
\operatorname{F1}(\mathcal{A},\mathcal{A}^{\ast})
=
\frac{
2|\mathcal{A}\cap\mathcal{A}^{\ast}|
}{
|\mathcal{A}|+|\mathcal{A}^{\ast}|+\epsilon
}.
\end{equation}

The consistency reward encourages the generated edits to be faithfully reflected
in the revised triplet set:
\begin{equation}
R_{\mathrm{cons}}
=
\frac{1}{|\mathcal{E}|}
\sum_{e\in\mathcal{E}}
C(e,\mathcal{T}^{1}),
\end{equation}
where $C(e,\mathcal{T}^{1})=1$ if edit $e$ is successfully applied and reflected
in $\mathcal{T}^{1}$, and $0$ otherwise.

In addition, $R_{\mathrm{det}}$ measures the final triplet-level HOI detection
quality of $\mathcal{T}^{1}$, considering localization, pair association, and
interaction correctness jointly. $P_{\mathrm{invalid}}$ penalizes invalid or
unparseable edit outputs, such as edits with illegal operation names or missing
required arguments. $P_{\mathrm{over}}$ penalizes unnecessary over-editing, which
discourages the policy from modifying triplets when the initial prediction is
already visually well grounded.

\paragraph{What Counts as an Invalid Edit Output.}
$P_{\mathrm{invalid}}$ is purely an \emph{executability} constraint: it checks only serialization validity, reference validity, and edit executability under the edit schema in Appendix~\ref{app:stage2_prompt}. It does \emph{not} rely on a predefined human-object-action compatibility table, a closed HOI vocabulary, or an action-object plausibility whitelist. Consequently, rare, unseen, or compositionally novel interactions are never penalized merely for being novel: a new verb in \texttt{Add\_A} or \texttt{Refine\_A} is treated as valid as long as the operation and its required arguments follow the schema. Semantic correctness is instead judged by the action, detection, and improvement rewards after execution, which preserves the separation between syntax-level validity and image-grounded correctness. Table~\ref{tab:app_invalid_types} lists the invalid-output types recognized by $P_{\mathrm{invalid}}$. Consistent with Table~\ref{tab:ablation_all}(d), removing $P_{\mathrm{invalid}}$ decreases Unseen/Full mAP from 19.94/25.37 to 18.54/23.95, confirming its role as an executability regularizer rather than a semantic restriction on open-vocabulary interactions.

\begin{table}[t]
\centering
\small
\caption{Invalid-output types checked by $P_{\mathrm{invalid}}$. The penalty depends only on whether an edit program can be parsed and deterministically executed, not on whether the interaction is semantically common, rare, or novel.}
\label{tab:app_invalid_types}
\begin{tabular}{@{}p{0.32\linewidth}p{0.60\linewidth}@{}}
\toprule
Invalid-output type & Example \\
\midrule
Malformed serialization & Invalid or incomplete JSON \\
Illegal operation & Operation outside the allowed edit-operation set \\
Missing required argument & \texttt{Adjust\_O} without \texttt{new\_object\_box} \\
Invalid reference & A nonexistent \texttt{target\_triplet\_id} \\
Malformed argument & Invalid coordinate structure or non-numeric values \\
\bottomrule
\end{tabular}
\end{table}

\section{Experimental Setting}
\label{sec:app:data_settings}
\noindent \textbf{Datasets.}
We evaluate the proposed RRL-HOI on two public benchmarks, HICO-DET~\cite{chao2018learning} and SWIG-HOI~\cite{wang2021discovering}.
HICO-DET contains 80 object classes, 117 interaction classes, and 600 HOI categories.
Following previous works \cite{lei2024exploring,lei2025open,lin2025sgc,wang2022learning}, we hold out 120 rare HOIs to simulate the open-vocabulary setting.
SWIG-HOI naturally contains unseen HOI classes in the test set.
At inference time, SWIG-HOI requires a comprehensive evaluation of performance on 1391 unseen, 2841 rare, and 1307 non-rare HOI classes, which puts high demands on the generalization of the OV-HOI detection model.

\noindent \textbf{Evaluation Metric.}
We use the mean Average Precision (mAP) as the evaluation metric on these datasets. Following prior works \citep{kim2022mstr,lei2024exploring,liu2026mamba,ning2023hoiclip,xu2025hoimamba,zhang2022efficient,wang2022learning}, a predicted HOI triplet is regarded as a true-positive HOI sample when the Intersection over Union (IoU) between the detected human and object bounding boxes and the corresponding ground-truth boxes is larger than 0.5, and the interaction class prediction is correct simultaneously.

\section{Additional Implementation Details}
\label{app:impl_details}

For both Qwen3-VL-8B and Qwen2.5-VL-7B, we use the same training and inference recipe unless otherwise specified. LoRA modules are inserted into the language decoder, including the attention projection layers and feed-forward projection layers. We use LoRA rank $r=64$, scaling factor $\alpha=128$, and LoRA dropout 0.05. All images are processed with the dynamic-resolution setting of the corresponding Qwen-VL backbone.

\textbf{Stage 1.}
The initial triplet generation adapter is trained with the objective in Eq.~(\ref{eq:init_loss}). The loss weights are set to $\lambda_b=2.0$ and $\lambda_a=1.0$. We use AdamW with betas $(0.9,0.999)$, weight decay 0.01, and a cosine learning-rate schedule with a warmup ratio of 0.03.

\textbf{Stage 2.}
Initial predictions are generated by the frozen Stage-1 model and then matched to ground-truth triplets using Hungarian matching. The affinity weights in Eq.~(\ref{eq:affinity_score}) are set to $\lambda_h=0.4$, $\lambda_o=0.4$, and $\lambda_i=0.2$. The verb confidence threshold $\gamma$ in Eq.~(\ref{eq:act_edit}) is set to 0.2, and at most the top-5 verbs are kept for each triplet. Box edits are generated when the matched human or object box has an IoU lower than 0.5.

\textbf{Stage 3.}
For GRPO training, reflection trajectories are sampled with temperature 0.7 and top-$p$ 0.9. The advantage normalization constant in Eq.~(\ref{eq:grpo_advantage}) is set to $1\times10^{-6}$. The reward weights in Eq.~(\ref{eq:reward}) are set to $\alpha_b=0.5$, $\alpha_p=0.5$, $\alpha_a=1.0$, $\alpha_c=0.2$, $\beta_i=1.0$, and $\beta_o=0.2$. The maximum number of executable edits is limited to 32 per image.

\textbf{Inference and Post-processing.}
Invalid JSON outputs and illegal edit operations are discarded. All revised boxes are clipped to the range $[0,1000]$. Multi-verb triplets are expanded into single-verb detections. Kept verbs inherit their original confidence scores, refined verbs inherit the scores of the replaced verbs, and newly added verbs use the maximum existing verb score of the same triplet or $\gamma=0.2$ if no previous verb exists. Duplicate detections are removed by triplet-level non-maximum suppression with an IoU threshold of 0.5.

\section{Additional Ablation Studies}
\label{app:additional_ablation}

To further analyze the sensitivity of RRL-HOI to key hyperparameters, we conduct additional ablation studies on the SWIG-HOI dataset using Qwen3-VL-8B as the default backbone. We evaluate three groups of hyperparameters: the Stage-1 loss weights, the Stage-2 matching affinity weights, and the Stage-3 reward weights.

\subsection{Effect of Stage-1 Loss Weights}
\label{app:loss_weight_ablation}

Table~\ref{tab:loss_weight_ablation} studies the influence of the loss weights in Eq.~(\ref{eq:init_loss}). Setting $\lambda_b=2.0$ and $\lambda_a=1.0$ achieves the best overall performance. Reducing $\lambda_b$ weakens box-coordinate supervision and leads to worse localization, while increasing $\lambda_a$ too much over-emphasizes interaction semantics and slightly harms rare-category performance. These results indicate that stronger box supervision is important for establishing reliable initial box-grounded triplets.

\begin{table}[t]
\centering
\small
\caption{Ablation study of Stage-1 loss weights on SWIG-HOI.}
\label{tab:loss_weight_ablation}
\begin{tabular}{cccccc}
\toprule
$\lambda_b$ & $\lambda_a$ & Non-rare & Rare & Unseen & Full \\
\midrule
0.5 & 1.0 & 28.91 & 23.85 & 18.31 & 23.66 \\
1.0 & 1.0 & 29.62 & 24.74 & 18.96 & 24.43 \\
2.0 & 0.5 & 29.88 & 24.36 & 18.72 & 24.25 \\
1.0 & 2.0 & 29.47 & 24.91 & 19.10 & 24.53 \\
3.0 & 1.0 & 30.18 & 25.06 & 19.43 & 24.85 \\
\rowcolor{blue!6}
\textbf{2.0} & \textbf{1.0} & \textbf{30.71} & \textbf{25.58} & \textbf{19.94} & \textbf{25.37} \\
\bottomrule
\end{tabular}
\end{table}

\subsection{Effect of Stage-2 Matching Affinity Weights}
\label{app:matching_weight_ablation}

Table~\ref{tab:matching_weight_ablation} evaluates the matching weights in Eq.~(\ref{eq:affinity_score}). The setting $\lambda_h=0.4$, $\lambda_o=0.4$, and $\lambda_i=0.2$ performs best. Compared with equal weighting, assigning slightly larger weights to human and object localization produces more reliable edit targets. In contrast, increasing the action weight improves semantic matching in some cases but makes the matching more sensitive to noisy initial verb predictions.

\begin{table}[t]
\centering
\small
\caption{Ablation study of Stage-2 matching affinity weights on SWIG-HOI.}
\label{tab:matching_weight_ablation}
\begin{tabular}{ccccccc}
\toprule
$\lambda_h$ & $\lambda_o$ & $\lambda_i$ & Non-rare & Rare & Unseen & Full \\
\midrule
0.33 & 0.33 & 0.34 & 29.84 & 24.69 & 18.97 & 24.47 \\
0.50 & 0.30 & 0.20 & 30.16 & 25.02 & 19.35 & 24.81 \\
0.30 & 0.50 & 0.20 & 30.05 & 24.93 & 19.28 & 24.72 \\
0.35 & 0.35 & 0.30 & 29.71 & 24.78 & 19.47 & 24.60 \\
0.45 & 0.45 & 0.10 & 30.22 & 25.13 & 19.21 & 24.84 \\
\rowcolor{blue!6}
\textbf{0.40} & \textbf{0.40} & \textbf{0.20} & \textbf{30.71} & \textbf{25.58} & \textbf{19.94} & \textbf{25.37} \\
\bottomrule
\end{tabular}
\end{table}

\subsection{Effect of Stage-3 Reward Weights}
\label{app:reward_weight_ablation}

Table~\ref{tab:reward_weight_ablation} studies the sensitivity of the reward weights in Eq.~(15). The default setting $\alpha_b=0.5$, $\alpha_p=0.5$, $\alpha_a=1.0$, $\alpha_c=0.2$, $\beta_i=1.0$, and $\beta_o=0.2$ achieves the best results. Reducing $\alpha_a$ weakens interaction-level verification and leads to a clear drop on rare and unseen categories, while further increasing it does not bring additional gains. Increasing $\alpha_b$ or $\alpha_p$ individually, or increasing both of them together, also underperforms the default setting, suggesting that overly strong localization or pair-association rewards may reduce the benefit of semantic refinement. In addition, changing $\alpha_c$, $\beta_i$, or $\beta_o$ degrades performance, showing that edit consistency, invalid-output penalty, and over-editing penalty are all important for stable policy optimization. Overall, these results indicate that RRL-HOI benefits from a balanced reward design, where interaction correctness receives stronger guidance while localization, pair association, consistency, and penalty terms jointly regularize the reflection policy.

\begin{table}[t]
\centering
\small
\caption{Ablation study of Stage-3 reward weights on SWIG-HOI.}
\label{tab:reward_weight_ablation}
\begin{tabular}{cccccccccc}
\toprule
$\alpha_b$ & $\alpha_p$ & $\alpha_a$ & $\alpha_c$ & $\beta_i$ & $\beta_o$ 
& Non-rare & Rare & Unseen & Full \\
\midrule
0.5 & 0.5 & 0.5 & 0.2 & 1.0 & 0.2 & 29.96 & 24.32 & 18.63 & 24.22 \\
1.0 & 0.5 & 1.0 & 0.2 & 1.0 & 0.2 & 30.18 & 24.91 & 19.05 & 24.68 \\
0.5 & 1.0 & 1.0 & 0.2 & 1.0 & 0.2 & 30.11 & 24.84 & 18.98 & 24.61 \\
1.0 & 1.0 & 1.0 & 0.2 & 1.0 & 0.2 & 30.25 & 24.88 & 18.91 & 24.65 \\
0.5 & 0.5 & 1.5 & 0.2 & 1.0 & 0.2 & 30.22 & 25.07 & 19.38 & 24.86 \\
0.5 & 0.5 & 1.0 & 0.0 & 1.0 & 0.2 & 29.78 & 24.39 & 18.73 & 24.24 \\
0.5 & 0.5 & 1.0 & 0.5 & 1.0 & 0.2 & 30.08 & 24.96 & 19.18 & 24.72 \\
0.5 & 0.5 & 1.0 & 0.2 & 0.5 & 0.2 & 29.94 & 24.78 & 19.12 & 24.58 \\
0.5 & 0.5 & 1.0 & 0.2 & 1.0 & 0.0 & 29.61 & 24.80 & 18.91 & 24.46 \\
0.5 & 0.5 & 1.0 & 0.2 & 1.0 & 0.5 & 30.05 & 25.02 & 19.31 & 24.77 \\
\rowcolor{blue!6}
\textbf{0.5} & \textbf{0.5} & \textbf{1.0} & \textbf{0.2} & \textbf{1.0} & \textbf{0.2} 
& \textbf{30.71} & \textbf{25.58} & \textbf{19.94} & \textbf{25.37} \\
\bottomrule
\end{tabular}
\end{table}

\section{Limitations and Future Work}
\label{app:limitations}

Although RRL-HOI achieves strong performance on open-vocabulary HOI detection, it still has several limitations. First, our experiments are conducted on two image-based benchmarks, HICO-DET and SWIG-HOI. While these benchmarks cover diverse human-object interactions, they cannot fully represent all real-world scenarios, such as videos, egocentric views, crowded scenes, low-resolution images, or interactions with severe occlusion. Second, RRL-HOI depends on the visual grounding and instruction-following ability of the underlying MLLM. When the base model fails to perceive small objects, ambiguous contact regions, or fine-grained spatial cues, the reflection policy may still produce incomplete or inaccurate revisions. Third, our reward design relies on ground-truth annotations during training and may not capture all semantic nuances of real-world interactions. Finally, the generate-and-revise inference process introduces additional computation compared with single-pass prediction, although the use of lightweight LoRA adapters avoids full-parameter fine-tuning.

Future work can improve RRL-HOI in several directions. One direction is to extend reflective revision from static images to video-based HOI detection, where temporal cues can help disambiguate subtle actions and human-object contact. Another direction is to improve uncertainty estimation and confidence calibration, allowing the model to better identify when a prediction should be revised or rejected. It is also promising to design more fine-grained rewards that account for long-tailed interactions, physical plausibility, and compositional generalization. In addition, future work may explore more efficient distillation or pruning strategies to reduce inference cost, as well as broader evaluations across more datasets, domains, and real-world deployment conditions.

\section{Societal Impacts}
\label{app:societal_impacts}

RRL-HOI aims to improve open-vocabulary human-object interaction detection by producing more accurate and visually grounded interaction predictions. This capability can have positive societal impacts in applications such as assistive technologies, human-robot collaboration, visual content understanding, and human-centric scene analysis. By reducing the reliance on closed-vocabulary detectors and full-parameter fine-tuning, RRL-HOI may also make open-vocabulary visual understanding more accessible and computationally efficient for research and practical applications.

However, human-object interaction detection also raises potential risks. More accurate human-centric perception systems could be misused for surveillance, behavioral profiling, or monitoring without consent. Prediction errors may also cause harm if the system is used in high-stakes scenarios, especially when the model misinterprets rare actions, ambiguous interactions, or culturally dependent behaviors. In addition, biases in training data or pretrained MLLMs may lead to uneven performance across different environments, activities, or demographic groups. Therefore, RRL-HOI should not be used as a standalone decision-making system in safety-critical or privacy-sensitive applications. We recommend human oversight, privacy-preserving data handling, consent-aware deployment, bias auditing, confidence calibration, and domain-specific validation before applying such systems in real-world settings.

\section{Isolating the Contribution of GRPO}
\label{app:grpo_isolation}

A central concern raised during review is whether the Stage-3 gain comes from GRPO itself rather than from the stronger MLLM backbone, longer supervised training, or a second generation pass. This appendix provides two controlled analyses that isolate outcome-driven policy optimization: an equal-budget continued-training control and a prediction-transition analysis. Unless otherwise noted, all results are on SWIG-HOI with the Qwen3-VL-8B backbone, under the same data split, prompts, edit space, reward weights, and decoding protocol as the main paper.

\subsection{Equal-Budget Continued-Training Control}
\label{app:eit_budget}

To exclude the possibility that the improvement merely comes from additional training, we compare GRPO against continued EIT starting from the same Stage-2 checkpoint, under matched data, optimizer updates, effective batch size, and token budget. As shown in Table~\ref{tab:app_eit_budget}, one additional EIT epoch brings only $+0.12$ Full mAP ($21.64 \rightarrow 21.76$), whereas one GRPO epoch adds $+3.73$ Full mAP ($\rightarrow 25.37$) and lifts Unseen mAP by a relative $26.8\%$ ($15.73 \rightarrow 19.94$). Thus GRPO remains $+3.61$ Full and $+3.92$ Unseen mAP above equal-budget continued EIT. Moreover, SFT$+$GRPO \emph{without} EIT reaches only 12.37/18.61 Unseen/Full mAP, confirming that the two stages are complementary rather than redundant: EIT teaches an executable edit language, while GRPO optimizes the executed final prediction.

\begin{table}[t]
\centering
\small
\caption{Equal-budget continued-training control from the same Stage-2 (EIT) checkpoint on SWIG-HOI. One GRPO epoch clearly outperforms one additional EIT epoch under a matched data and compute budget.}
\label{tab:app_eit_budget}
\resizebox{\linewidth}{!}{%
\begin{tabular}{@{}lcccc@{}}
\toprule
Continued training from the same EIT checkpoint & Non-rare & Rare & Unseen & Full \\
\midrule
No additional training & 27.49 & 21.85 & 15.73 & 21.64 \\
One additional EIT epoch & 27.55 & 21.92 & 16.02 & 21.76 \\
\rowcolor{blue!6}
One GRPO epoch & \textbf{30.71} & \textbf{25.58} & \textbf{19.94} & \textbf{25.37} \\
\midrule
GRPO gain over continued EIT & +3.16 & +3.66 & +3.92 & +3.61 \\
\bottomrule
\end{tabular}}
\end{table}

\subsection{Prediction-Transition and Harmful-Edit Analysis}
\label{app:transition}

Accuracy alone does not reveal \emph{how} reflection changes predictions. We therefore trace each initial triplet through its \texttt{triplet\_id} and classify correctness before and after reflection, which directly measures whether reflection damages initially correct predictions. As shown in Table~\ref{tab:app_transition}, adding GRPO on top of EIT reduces harmful edits (correct $\rightarrow$ incorrect) from 8.4\% to 4.8\% (a 42.9\% relative reduction), raises the correction rate (incorrect $\rightarrow$ correct) from 25.1\% to 33.7\%, and increases newly created true positives per image from 0.28 to 0.41. This indicates that GRPO learns to prefer edits with positive net outcomes rather than simply producing more edits.

\begin{table}[t]
\centering
\small
\caption{Prediction-transition analysis on SWIG-HOI. Each initial triplet is tracked by its \texttt{triplet\_id} and classified before and after reflection. GRPO reduces harmful edits and increases the correction rate over EIT.}
\label{tab:app_transition}
\resizebox{\linewidth}{!}{%
\begin{tabular}{@{}lccccc@{}}
\toprule
Reflection policy & \makecell{Correct$\rightarrow$\\Correct} & \makecell{Correct$\rightarrow$\\Incorrect} & \makecell{Incorrect$\rightarrow$\\Correct} & \makecell{Incorrect$\rightarrow$\\Incorrect} & \makecell{New TPs\\/image} \\
\midrule
EIT & 91.6\% & 8.4\% & 25.1\% & 74.9\% & 0.28 \\
\rowcolor{blue!6}
EIT $+$ GRPO & \textbf{95.2\%} & \textbf{4.8\%} & \textbf{33.7\%} & \textbf{66.3\%} & \textbf{0.41} \\
\bottomrule
\end{tabular}}
\end{table}

\section{Backbone Scaling and Adapter Design}
\label{app:scaling_adapter}

Reviewers also asked whether the gains are an artifact of using a larger MLLM, and whether the separate-adapter design is justified. This appendix addresses both questions with a same-family scaling study and a parameter-matched adapter ablation.

\subsection{Same-Family Backbone Scaling}
\label{app:scaling}

We repeat the full three-stage pipeline on Qwen3-VL-2B, 4B, and 8B. For all backbones, the data split, prompts, dynamic-resolution policy, coordinate quantization, LoRA setup, edit space, reward coefficients, and decoding protocol are unchanged. As shown in Table~\ref{tab:app_scaling}, the GRPO-over-EIT gain is consistent across model sizes ($+2.80$/$+3.21$/$+3.73$ Full mAP for 2B/4B/8B), and the improvement of executable editing plus GRPO over the SFT initial prediction holds at every scale. This shows that the benefit comes from the reflective revision mechanism rather than merely from a larger backbone, and the same reward coefficients are reused across all scales without model-specific retuning.

\begin{table}[t]
\centering
\small
\caption{Same-family backbone scaling on SWIG-HOI (Unseen/Full mAP). Each backbone uses an identical data split, prompts, resolution policy, quantization, LoRA setup, edit space, reward weights, and decoding protocol.}
\label{tab:app_scaling}
\resizebox{\linewidth}{!}{%
\begin{tabular}{@{}lcccc@{}}
\toprule
Backbone & SFT (Unseen/Full) & $+$EIT (Unseen/Full) & $+$GRPO (Unseen/Full) & GRPO gain over EIT \\
\midrule
Qwen3-VL-2B & 3.92 / 10.48 & 11.74 / 17.51 & 14.68 / 20.31 & +2.94 / +2.80 \\
Qwen3-VL-4B & 4.87 / 12.26 & 13.92 / 19.83 & 17.46 / 23.04 & +3.54 / +3.21 \\
\rowcolor{blue!6}
Qwen3-VL-8B & 5.69 / 13.39 & 15.73 / 21.64 & \textbf{19.94 / 25.37} & +4.21 / +3.73 \\
\bottomrule
\end{tabular}}
\end{table}

\subsection{Shared versus Separate Adapters}
\label{app:adapter}

RRL-HOI decouples the initial image-to-triplet generator ($\phi_A$) from the image-plus-triplet-to-edit reflection policy ($\phi_B$) using two separate LoRA adapters. During EIT and GRPO, $\phi_A$ is frozen, which prevents the initial prediction distribution and the automatically constructed edit targets from drifting together. To verify that this decoupling is beneficial rather than simply a matter of using more parameters, we compare a single shared adapter against separate adapters at a matched parameter budget. As shown in Table~\ref{tab:app_adapter}, a shared rank-128 adapter has the same total LoRA parameters as two separate rank-64 adapters (377.5M), yet the separate design improves Unseen/Full mAP by 1.51/1.31 points. This supports decoupling initial generation from reflection so that reflection-policy optimization does not destabilize the initial prediction distribution.

\begin{table}[t]
\centering
\small
\caption{Parameter-matched shared versus separate adapter ablation on SWIG-HOI. At an equal parameter budget (shared rank-128 vs.\ separate rank-64$+$64), separate adapters perform consistently better.}
\label{tab:app_adapter}
\resizebox{\linewidth}{!}{%
\begin{tabular}{@{}lccc@{}}
\toprule
Adapter design & Total LoRA params & Unseen & Full \\
\midrule
One shared adapter, rank 64 & 188.7M & 17.62 & 22.94 \\
One shared adapter, rank 128 & 377.5M & 18.43 & 24.06 \\
\rowcolor{blue!6}
Separate adapters, rank 64$+$64 & 377.5M & \textbf{19.94} & \textbf{25.37} \\
\bottomrule
\end{tabular}}
\end{table}

\section{Visual Grounding versus Annotation Alignment}
\label{app:blind_study}

A key concern is whether RRL-HOI genuinely reduces visually unsupported interaction predictions or merely conforms to dataset-specific labeling conventions. To disentangle these two effects, we conduct a ground-truth-blind visual-support study in which annotators judge predictions using only visual evidence.

\paragraph{Protocol.}
We sample 300 SWIG-HOI prediction instances balanced across the non-rare, rare, and unseen splits. Three annotators see only the input image, the predicted boxes, and the predicted interaction; benchmark labels, the model stage, and the before/after order are all hidden. Each prediction is labeled as \emph{Supported}, \emph{Unsupported}, \emph{Contradicted}, or \emph{Ambiguous}; \emph{Unsupported} and \emph{Contradicted} are grouped as visually unsupported, and \emph{Ambiguous} cases are excluded from the main calculation. Inter-annotator agreement is substantial (Fleiss' $\kappa = 0.71$).

\paragraph{Results.}
As shown in Table~\ref{tab:app_blind_transition}, visually unsupported predictions drop from 40.7\% (initial SFT) to 20.3\% (EIT$+$GRPO), while 93.3\% of initially supported predictions are preserved. To further separate visual support from annotation conformity, we examine 90 initial predictions that are absent from the benchmark verb annotations (Table~\ref{tab:app_unannotated}). If reflection merely forced predictions toward benchmark labels, visually supported and unsupported unannotated predictions would be removed at similar rates. Instead, RRL-HOI preserves 87.5\% of visually supported but unannotated predictions while removing or correcting 76.0\% of visually unsupported ones, showing that the model corrects by visual evidence rather than by conforming to labels. We therefore state the claim precisely: RRL-HOI reduces visually unsupported interaction predictions while also improving benchmark-label alignment.

\begin{table}[t]
\centering
\small
\caption{Ground-truth-blind visual-support transitions on 300 SWIG-HOI predictions. Annotators see only the image, predicted boxes, and predicted interaction. EIT$+$GRPO removes visually unsupported predictions while preserving initially supported ones.}
\label{tab:app_blind_transition}
\resizebox{\linewidth}{!}{%
\begin{tabular}{@{}lcccc@{}}
\toprule
Prediction stage & \makecell{Visually\\unsupported $\downarrow$} & \makecell{Unsupport $\rightarrow$\\support $\uparrow$} & \makecell{Support $\rightarrow$\\unsupport $\downarrow$} & \makecell{Support\\preserved $\uparrow$} \\
\midrule
Initial SFT & 122/300 (40.7\%) & -- & -- & -- \\
SFT $+$ EIT & 86/300 (28.7\%) & 51/122 (41.8\%) & 15/178 (8.4\%) & 163/178 (91.6\%) \\
\rowcolor{blue!6}
SFT $+$ EIT $+$ GRPO & \textbf{61/300 (20.3\%)} & \textbf{73/122 (59.8\%)} & \textbf{12/178 (6.7\%)} & \textbf{166/178 (93.3\%)} \\
\bottomrule
\end{tabular}}
\end{table}

\begin{table}[t]
\centering
\small
\caption{Behavior on 90 initial predictions absent from benchmark verb annotations. RRL-HOI preferentially preserves visually supported unannotated predictions and corrects visually unsupported ones, rather than conforming to labels.}
\label{tab:app_unannotated}
\resizebox{\linewidth}{!}{%
\begin{tabular}{@{}lccc@{}}
\toprule
Prediction absent from benchmark annotation & Number & After EIT & After EIT$+$GRPO \\
\midrule
Visually supported but unannotated & 40 & 33/40 preserved (82.5\%) & 35/40 preserved (87.5\%) \\
Visually unsupported and unannotated & 50 & 27/50 removed or corrected (54.0\%) & 38/50 removed or corrected (76.0\%) \\
\bottomrule
\end{tabular}}
\end{table}

\begin{figure}[!t]
\centering
\begin{minipage}{0.95\linewidth}
\begin{promptbox}
You are an open-vocabulary human-object interaction detector.
Given an input image, detect all visible human-object interaction triplets.

# Input:
Image: {image}

# Task:
Generate an initial set of box-level HOI triplets. Each triplet should contain:
1. The human bounding box.
2. The object bounding box.
3. The object category.
4. One or more interaction verbs.
5. A confidence score for each interaction verb.

# Output requirements:
1. Return JSON only.
2. Use normalized integer coordinates in [0, 1000].
3. Each box should be represented as [x1, y1, x2, y2].
4. Do not use external proposals or candidate boxes.
5. Do not output free-form explanations.
6. If no valid interaction is visible, return an empty triplet list.

# Output format:
{
  "triplets": [
    {
      "triplet_id": 1,
      "human_box": [x1, y1, x2, y2],
      "object_box": [x1, y1, x2, y2],
      "object_category": "object name",
      "interactions": [
        {
          "verb": "interaction verb",
          "score": 0.0
        }
      ]
    }
  ]
}
\end{promptbox}
\end{minipage}
\caption{Prompt design for Stage-1 initial HOI triplet generation.}
\label{fig:stage1_prompt}
\end{figure}

\begin{figure}[!t]
\centering
\begin{minipage}{0.95\linewidth}
\begin{promptbox}
{
  "triplets": [
    {
      "triplet_id": "integer, unique triplet index",
      "human_box": "[x1, y1, x2, y2], normalized integers in [0, 1000]",
      "object_box": "[x1, y1, x2, y2], normalized integers in [0, 1000]",
      "object_category": "open-vocabulary object name",
      "interactions": [
        {
          "verb": "open-vocabulary interaction verb",
          "score": "float in [0, 1]"
        }
      ]
    }
  ]
}
\end{promptbox}
\end{minipage}
\caption{Structured JSON schema for initial box-level HOI triplets.}
\label{fig:triplet_schema}
\end{figure}

\begin{figure}[!t]
\centering
\begin{minipage}{0.95\linewidth}
\begin{promptbox}
You are a structured HOI reflection model.
Given an image and an initial set of HOI triplets, verify whether each triplet is visually grounded and revise it when necessary.

# Input:
Image: {image}

Initial triplets:
{initial_triplets}

# Allowed edit types:
1. Box editing:
   - Keep_B: keep the current boxes.
   - Adjust_H: refine the human box.
   - Adjust_O: refine the object box.
   - Replace_H: replace the human box.
   - Replace_O: replace the object box.

2. Pair rebinding:
   - Rebind_H: bind the interaction to another human.
   - Rebind_O: bind the interaction to another object.
   - Swap_P: swap the human-object pairing between triplets.
   - Remove_P: remove an invalid human-object pair.

3. Interaction editing:
   - Keep_A: keep the current interaction verbs.
   - Add_A: add visually supported interaction verbs.
   - Remove_A: remove visually unsupported interaction verbs.
   - Refine_A: replace confusing verbs with more accurate ones.

# Instructions:
1. Check whether the human box covers the interaction subject.
2. Check whether the object box covers the interaction target.
3. Check whether the human-object pair is correctly bound.
4. Check whether each interaction verb is supported by visual evidence.
5. Output executable edits only.
6. Do not output free-form reasoning.
7. Ground-truth annotations are not provided and should not be assumed.

# Output format:
{
  "edits": [
    {
      "edit_id": 1,
      "target_triplet_id": 1,
      "edit_type": "box | pair | action",
      "operation": "operation name",
      "arguments": {}
    }
  ]
}
\end{promptbox}
\end{minipage}
\caption{Prompt design for Stage-2 structured triplet reflection.}
\label{fig:stage2_prompt}
\end{figure}

\begin{figure}[!t]
\centering
\begin{minipage}{0.95\linewidth}
\begin{promptbox}
{
  "edits": [
    {
      "edit_id": "integer, unique edit index",
      "target_triplet_id": "integer, the triplet to be edited",
      "edit_type": "box | pair | action",
      "operation": "Keep_B | Adjust_H | Adjust_O | Replace_H | Replace_O | Rebind_H | Rebind_O | Swap_P | Remove_P | Keep_A | Add_A | Remove_A | Refine_A",
      "arguments": {
        "new_human_box": "[optional; required for Adjust_H or Replace_H]",
        "new_object_box": "[optional; required for Adjust_O or Replace_O]",
        "new_human_ref": "[optional; required for Rebind_H]",
        "new_object_ref": "[optional; required for Rebind_O]",
        "paired_triplet_id": "[optional; required for Swap_P]",
        "add_verbs": "[optional; required for Add_A]",
        "remove_verbs": "[optional; required for Remove_A]",
        "old_verb": "[optional; required for Refine_A]",
        "new_verb": "[optional; required for Refine_A]"
      }
    }
  ]
}
\end{promptbox}
\end{minipage}
\caption{Structured JSON schema for executable triplet-level reflection edits.}
\label{fig:edit_schema}
\end{figure}

\begin{figure}[!t]
\centering
\begin{minipage}{0.95\linewidth}
\begin{promptbox}
You are a reflective HOI revision policy.
Given an image and an initial set of HOI triplets, generate a structured edit sequence that improves the final HOI prediction.

# Input:
Image: {image}

Initial triplets:
{initial_triplets}

# Objective:
Revise the initial triplets only when the edit is visually justified.
Prefer edits that improve:
1. Human/object localization.
2. Human-object pair binding.
3. Interaction verb correctness.
4. Output validity and edit consistency.

# Constraints:
1. Return JSON only.
2. Use only the allowed edit operations.
3. Do not generate explanations outside the JSON.
4. Avoid unnecessary edits.
5. Avoid creating excessive triplets.
6. All revised boxes must use normalized integer coordinates in [0, 1000].

# Output format:
{
  "edits": [
    {
      "edit_id": 1,
      "target_triplet_id": 1,
      "edit_type": "box | pair | action",
      "operation": "operation name",
      "arguments": {}
    }
  ]
}
\end{promptbox}
\end{minipage}
\caption{Prompt design for Stage-3 GRPO sampling and inference-time reflection.}
\label{fig:stage3_prompt}
\end{figure}

\FloatBarrier
\clearpage

\clearpage
\section*{NeurIPS Paper Checklist}

\begin{enumerate}

\item {\bf Claims}
    \item[] Question: Do the main claims made in the abstract and introduction accurately reflect the paper's contributions and scope?
    \item[] Answer: \answerYes{}
    \item[] Justification: The abstract and introduction make claims that accurately reflect the paper’s contributions and scope.

\item {\bf Limitations}
    \item[] Question: Does the paper discuss the limitations of the work performed by the authors?
    \item[] Answer: \answerYes{}
    \item[] Justification: This paper discusses the limitations of the work in Appendix \ref{app:limitations}.

\item {\bf Theory assumptions and proofs}
    \item[] Question: For each theoretical result, does the paper provide the full set of assumptions and a complete (and correct) proof?
    \item[] Answer: \answerNA{}
    \item[] Justification: There are no theoretical results.

    \item {\bf Experimental result reproducibility}
    \item[] Question: Does the paper fully disclose all the information needed to reproduce the main experimental results of the paper to the extent that it affects the main claims and/or conclusions of the paper (regardless of whether the code and data are provided or not)?
    \item[] Answer: \answerYes{}
    \item[] Justification: This work provides all the information needed to reproduce the main experimental results of the paper in the Implementation Details.

\item {\bf Open access to data and code}
    \item[] Question: Does the paper provide open access to the data and code, with sufficient instructions to faithfully reproduce the main experimental results, as described in supplemental material?
    \item[] Answer: \answerNo{}
    \item[] Justification: The data and code will be released upon the publication of our paper.

\item {\bf Experimental setting/details}
    \item[] Question: Does the paper specify all the training and test details (e.g., data splits, hyperparameters, how they were chosen, type of optimizer) necessary to understand the results?
    \item[] Answer: \answerYes{}
    \item[] Justification: The experimental setup, including data splits, training, and testing details, are provided in the Method and Experiments sections.

\item {\bf Experiment statistical significance}
    \item[] Question: Does the paper report error bars suitably and correctly defined or other appropriate information about the statistical significance of the experiments?
    \item[] Answer: \answerNo{}
    \item[] Justification: We follow the default evaluations protocols in the HOI detection field, which doesn’t require error bars.

\item {\bf Experiments compute resources}
    \item[] Question: For each experiment, does the paper provide sufficient information on the computer resources (type of compute workers, memory, time of execution) needed to reproduce the experiments?
    \item[] Answer: \answerYes{}
    \item[] Justification: We provide them in the implementation details of the main paper and the Appendix.
    
\item {\bf Code of ethics}
    \item[] Question: Does the research conducted in the paper conform, in every respect, with the NeurIPS Code of Ethics \url{https://neurips.cc/public/EthicsGuidelines}?
    \item[] Answer: \answerYes{}
    \item[] Justification: This work conforms to the NeurIPS Code of Ethics.

\item {\bf Broader impacts}
    \item[] Question: Does the paper discuss both potential positive societal impacts and negative societal impacts of the work performed?
    \item[] Answer: \answerYes{}
    \item[] Justification: The broader impacts discussion is provided in the Appendix.
    
\item {\bf Safeguards}
    \item[] Question: Does the paper describe safeguards that have been put in place for responsible release of data or models that have a high risk for misuse (e.g., pre-trained language models, image generators, or scraped datasets)?
    \item[] Answer: \answerNA{}
    \item[] Justification: This work does not release high-risk models or datasets.

\item {\bf Licenses for existing assets}
    \item[] Question: Are the creators or original owners of assets (e.g., code, data, models), used in the paper, properly credited and are the license and terms of use explicitly mentioned and properly respected?
    \item[] Answer: \answerYes{}
    \item[] Justification: We cite the original paper that produced the code package or dataset.

\item {\bf New assets}
    \item[] Question: Are new assets introduced in the paper well documented and is the documentation provided alongside the assets?
    \item[] Answer: \answerYes{}
    \item[] Justification: We will provide the code to facilitate communication among researchers.

\item {\bf Crowdsourcing and research with human subjects}
    \item[] Question: For crowdsourcing experiments and research with human subjects, does the paper include the full text of instructions given to participants and screenshots, if applicable, as well as details about compensation (if any)? 
    \item[] Answer: \answerNA{}
    \item[] Justification: The paper does not involve crowdsourcing nor research with human subjects.

\item {\bf Institutional review board (IRB) approvals or equivalent for research with human subjects}
    \item[] Question: Does the paper describe potential risks incurred by study participants, whether such risks were disclosed to the subjects, and whether Institutional Review Board (IRB) approvals (or an equivalent approval/review based on the requirements of your country or institution) were obtained?
    \item[] Answer: \answerNA{}
    \item[] Justification: There is no research with human subjects in this work.

\item {\bf Declaration of LLM usage}
    \item[] Question: Does the paper describe the usage of LLMs if it is an important, original, or non-standard component of the core methods in this research? Note that if the LLM is used only for writing, editing, or formatting purposes and does \emph{not} impact the core methodology, scientific rigor, or originality of the research, declaration is not required.
    \item[] Answer: \answerYes{}
    \item[] Justification: We describe the use of LLMs as an important component of the core method.

\end{enumerate}

\end{document}